\documentclass{fairmeta}

\usepackage{amsmath,amssymb,amsthm,mathtools}
\usepackage{algorithm}
\usepackage{algorithmic}
\newcommand{\model}{batched transformer}

\newcommand{\bt}[1]{\mbox{BT-#1}}

\newcommand{\mce}{mCE}
\newcommand{\RMSNorm}{\operatorname{RMSNorm}}
\newcommand{\Attn}{\operatorname{Attn}}
\newcommand{\FFN}{\operatorname{FFN}}
\newcommand{\Sinkhorn}{\operatorname{Sinkhorn}}
\newcommand{\softmax}{\operatorname{softmax}}

\newif\ifMetaPreprint
\newcommand{\ArchitectureFigureWidth}{\columnwidth}
\newcommand{\ManuscriptFloatPlacement}{t}
\newcommand{\CompactTablePlacement}{!htb}
\newcommand{\DownstreamTableHeader}[2]{#1 #2}
\newcommand{\beginManuscriptFloat}[2][\ManuscriptFloatPlacement]{%
  \edef\manuscriptFloatStart{\noexpand\begin{#2}[#1]}%
  \manuscriptFloatStart
}
\newcommand{\maybegraphic}[2]{%
  \IfFileExists{#2}{\includegraphics[#1]{#2}}%
  {\fbox{\parbox{0.9\linewidth}{\centering\small Missing figure \texttt{\detokenize{#2}}}}}}
\newcommand{\maybetable}[1]{%
  \IfFileExists{#1}{\input{#1}}%
  {\par\noindent\fbox{\parbox{0.9\linewidth}{\centering\small Missing table \texttt{\detokenize{#1}}}}\par}}

\MetaPreprinttrue
\renewcommand{\ArchitectureFigureWidth}{0.68\linewidth}

\renewcommand{\ManuscriptFloatPlacement}{htbp}
\renewcommand{\CompactTablePlacement}{htbp}
\newcommand{\MainTextFloatLayout}{%
  \value{topnumber}=1\relax
  \value{bottomnumber}=1\relax
  \value{totalnumber}=2\relax
  \renewcommand{\bottomfraction}{0.42}%
  \renewcommand{\floatpagefraction}{0.75}%
}

\newcommand{\PreprintAppendixLayout}{%
  \setcounter{topnumber}{2}%
  \setcounter{totalnumber}{3}%
  \renewcommand{\bottomfraction}{0.5}%
  \renewcommand{\floatpagefraction}{0.75}%
  \RenewDocumentEnvironment{table*}{O{t}}{\begin{table}[htbp]}{\end{table}}%
}
\renewcommand{\DownstreamTableHeader}[2]{\shortstack[r]{#1\\#2}}

\title{Easy Scaling with Batched Transformers}
\hypersetup{
  pdftitle={Easy Scaling with Batched Transformers},
  pdfauthor={Yuhang Zhou, Jianyu Wang, Xiangjun Fan, Chong Wang}
}

\author{Yuhang Zhou}
\author{Jianyu Wang}
\author{Xiangjun Fan}
\author{Chong Wang}

\affiliation{Meta AI}

\abstract{Large language models are usually de-risked by training a ladder of smaller models and extrapolating a scaling law, which is computationally costly and not always reliable.
In this paper, we present batched transformers, which run several narrow transformer lanes with separate weights and mix their residual streams after every sublayer with a learned doubly stochastic matrix.
Lane count adds a second scaling axis: reducing lanes produces a computationally inexpensive slice with the target's lane shape, measuring loss at the target lane size so only a cross-lane ratio is extrapolated.
We show that loss is predictable along both axes, that learning rates transfer across lane counts, and that slices can forecast and monitor a large training run.
In a pre-registered test at 4.5B non-embedding parameters, a two-lane slice forecasts the final loss within 1.3 milli-nats (68\% band $\pm 10.7$) using 2.4\% of target training compute after 14\% reusable calibration.
At matched non-embedding parameters and tokens, 16-lane models match or beat dense baselines across 76M--4.5B.
}

\date{December 18, 2026}
\correspondence{Yuhang Zhou (\email{zyhang@meta.com}) and Chong Wang (\email{chongw@meta.com})}

\begin{document}
\begingroup
\MainTextFloatLayout
\maketitle

\section{Introduction}
\label{sec:intro}

Large language models are trained at a scale that is rarely repeated, so a large run is usually de-risked in advance: one trains a ladder of smaller models, fits a scaling law to their losses and extrapolates \citep{kaplan2020scaling,hoffmann2022training,openai2023gpt4,grattafiori2024llama3}. 
The ladder is computationally expensive\footnote{Throughout, \emph{cost} denotes computational cost.}, and its members are smaller relatives of the target rather than the target itself.

In this paper, we ask whether an architecture can make scaling easier to predict.
Inspired by the parallel track transformers~\citep{wang2026parallel}, we present the \emph{batched transformer}, which runs $n$ narrow transformer \emph{lanes} with separate weights side by side. 
The lanes share the vocabulary interface and exchange information after each sublayer through a learned doubly stochastic mixing matrix, using Sinkhorn normalization as in manifold-constrained hyper-connections (mHC) \citep{xie2025mhc}.
Two properties follow.
First, the model has two scaling axes, the size of a lane and the number of lanes. 
Second, the same model with fewer lanes is a \emph{slice} of it: a sample of the target with the target's lane shape, data and recipe, rather than a smaller relative.

Using slices in place of a ladder raises two questions: how the loss changes as lanes are added, and whether a learning rate that suits a slice also suits the full model. 
Fortunately, both have simple answers.
Loss follows a single law in lane size and lane count, and the learning rate transfers across lane counts with the recipe's own rule. 
Building on this, we give a protocol that de-risks a large run from two aspects.
1) A two-lane slice trained on the target's number of tokens per parameter forecasts the final loss. 
Unlike a standard scaling law,  it measures the loss at the target's lane size and extrapolates only its ratio to the full model. 
2) A one-lane slice trained on the target's own data rehearses the run: it shares the run's loss spikes and the shape of its loss curve, and across five scales, it forecast the final loss from half of training.

We tested the forecasts blind on our largest model, with 4.5B non-embedding parameters. 
A two-lane slice trained with 2.4\% of the target's compute (after 14\% reusable calibration) forecast its final loss within 1.3 milli-nats (68\% band $\pm 10.7$). 
At matched non-embedding parameters and training tokens, batched transformers match or beat dense transformers from 76M to 4.5B, though with higher accelerator time per update. We expect further optimization---similar to the track parallelism in~\cite{wang2026parallel}---to significantly reduce GPU step time, and we leave this for future work.

This paper is organized as follows.
In Section~\ref{sec:model}, we describe how batched transformers mix information across lanes, explain how we match their parameter counts to those of dense transformers, and define the smaller slices used for forecasting.
Section~\ref{sec:related} reviews related work.
In Section~\ref{sec:method}, we present the scaling law in lane size and lane count, the learning-rate transfer rule, and forecasting from a slice.
Section~\ref{sec:derisk} combines these tools with a rehearsal to monitor a large run.
Section~\ref{sec:experiments} reports experiments from 76M to 4.5B non-embedding parameters, including the pre-registered 4.5B test. 
We conclude and discuss future work in Section~\ref{sec:conclusion}.

\begin{figure}[t]
\centering
\maybegraphic{width=\ArchitectureFigureWidth}{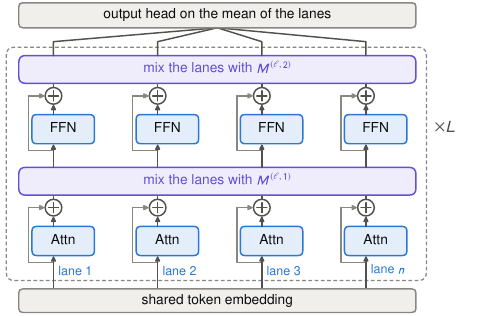}
\caption{A batched transformer with $n$ lanes (four drawn).
Each lane is a narrow transformer with its own weights, and all lanes start from the same token embedding.
After every attention and FFN sublayer, a learned doubly stochastic matrix $M = \Sinkhorn(Z)$ mixes the lanes' residual streams (Eqs.~\ref{eq:attn} and~\ref{eq:ffn}).
The output head reads the mean of the lanes.}
\label{fig:model}
\end{figure}

\section{Batched transformers}
\label{sec:model}

We describe the batched transformer's lane structure and mixing rule, show how to match its parameter count to that of a dense transformer, and define slices that use fewer lanes while preserving the shape of each lane.

\subsection{The model}
A batched transformer (BT) consists of $n$ lanes (Figure~\ref{fig:model}).
We denote this model by \bt{n}. 
Each lane is a decoder-only transformer (pre-norm in this paper) with $L$ layers, width $d'$, $h'$ attention heads and feed-forward (FFN) width $f'$, and each lane has its own weights. 
Let $h_i^{(\ell)} \in \mathbb{R}^{d'}$ be the state of lane $i$ at one position after layer $\ell$.
All lanes start from the same token embedding, $h_i^{(0)} = E x_t$, where $E$ is a single embedding table and $x_t$ the input token. 
Layer $\ell$ applies each lane's attention and FFN sublayers and mixes the lanes after each of them,
\begin{align}
    a_i &= h_i^{(\ell-1)} + \Attn_{\ell,i}\bigl(\RMSNorm(h_i^{(\ell-1)})\bigr), \nonumber\\
    \tilde a_i &= \textstyle\sum_{j=1}^{n} M^{(\ell,1)}_{ij}\, a_j, \label{eq:attn}\\
    b_i &= \tilde a_i + \FFN_{\ell,i}\bigl(\RMSNorm(\tilde a_i)\bigr), \nonumber\\
    h_i^{(\ell)} &= \textstyle\sum_{j=1}^{n} M^{(\ell,2)}_{ij}\, b_j. \label{eq:ffn}
\end{align}
The output head reads the mean of the lanes, $p(x_{t+1} \mid x_{\le t}) = \softmax\bigl(U \RMSNorm(\tfrac{1}{n}\sum_i h_i^{(L)})\bigr)$, with an output matrix $U$ that is not tied to $E$.

Each mixing matrix is $M = \Sinkhorn(Z)$, where $Z$ is an $n \times n$ matrix of learned logits and $\Sinkhorn$ alternately normalizes the rows and columns of $\exp(Z)$ \citep{sinkhorn1964relationship,sinkhorn1967concerning}. 
The result is doubly stochastic, as in mHC \citep{xie2025mhc}. 
Its rows sum to one, so each lane receives a convex combination of the lanes, and its columns sum to one, so mixing preserves the lane mean that the output head reads; the last mixing matrix is therefore omitted. 
The two mixers per layer add $2Ln^2$ parameters.
Appendix~\ref{app:arch} gives the mixer initialization and its computational cost.

Mixing places the model between two familiar ones. 
Without mixing ($M = I$), the lanes are independent narrow transformers that share a vocabulary interface. 
With uniform mixing ($M = \tfrac{1}{n}\mathbf{1}\mathbf{1}^{\top}$), every lane holds the same state, and the model computes the function of a dense transformer of width $d'$ with $nh'$ heads and FFN width $nf'$; the only differences are a factor of $1/n$ on each sublayer's output and the per-lane normalization gains. 
A learned doubly stochastic mix lets training choose a point between these two ends at every sublayer. 
Appendix~\ref{app:ablations} shows that this choice matters, and so does mixing after every sublayer.

\subsection{Matching a dense transformer}
\label{sec:densematch}
We match a batched transformer and a dense baseline in depth and non-embedding parameter count so that both architectures use the same parameter budget.
Let $d$, $H$, and $f$ be the dense model's residual width, head count, and FFN width, and let $p$ be the head dimension shared by both models.
With equal query, key, and value head counts, the four attention projections (query, key, value, and output) \citep{vaswani2017attention} and the three SwiGLU matrices \citep{shazeer2020glu} give
\begin{align*}
P_{\mathrm{dense}}^{\mathrm{mat}} &= Ld(4pH+3f), \\
P_{\mathrm{BT}}^{\mathrm{mat}} &= nLd'(4ph'+3f').
\end{align*}
When the heads and FFN units divide evenly across the lanes, we preserve the residual width and partition the two sublayers:
\[
d' = d,\qquad h' = H/n,\qquad f' = f/n.
\]
This gives both models the same number of attention and FFN weights\footnote{Note that this setup can significantly increase the total residual bandwidth for BT-$n$ models while preserving the embedding dimension. We leave addressing these potential confounding factors in a more comprehensive setup for future work.}.
When the heads require rounding, we round up the per-lane head count and narrow the lane width to match the budget.
We describe the FFN allocation by $k=nf'/d'$, the total FFN width across lanes divided by the lane width.
Appendix~\ref{app:arch} gives the ladder shapes, the full parameter counts with normalization and mixing, and the controls for head rounding.

\subsection{Slices}
\label{sec:slices}
A slice of a batched transformer uses fewer lanes while preserving the residual width, attention head count, FFN width, and depth of each lane.
The one-lane slice \bt{1} is a narrow dense transformer, and \bt{2} is the smallest slice that mixes information across lanes.
Consider a slice with $n$ lanes and a target with $m$ lanes.
Let $P_j$ count the parameters in the lane blocks, $D_j$ count training tokens, and $C_j$ denote the total training computation within those blocks for a model with $j$ lanes.
Since each lane has the same shape, its parameter count and computation per token are fixed.
Summing across lanes gives
\[
\frac{P_n}{P_m} = \frac{n}{m},
\qquad
\frac{C_n}{C_m} = \frac{n}{m}\,\frac{D_n}{D_m}.
\]
Section~\ref{sec:method} uses slices at matched tokens per parameter to forecast final loss and slices trained on the target's token sequence to rehearse the run.

\subsection{Related work}
\label{sec:related}
Hyper-connections keep $n$ copies of one residual stream that a single shared layer at each depth reads and writes \citep{zhu2025hyper}, mHC makes their mixing doubly stochastic \citep{xie2025mhc}, and xHC and go-mHC treat the number of streams as a scaling axis \citep{zhang2026xhc,dandachi2026gomhc}.
More streams widen the residual state at fixed layer weights, whereas every lane of a batched transformer has its own layers, so the number of lanes multiplies the parameters and the computation and becomes a size axis.
Parallel Track Transformers also give tracks separate weights but combine them with a fixed all-reduce every 2 to 8 layers to reduce communication \citep{wang2026parallel}, whereas batched transformers mix their lanes with learned matrices after every sublayer.
ParScale shares backbone weights across its streams with stream-specific input transformations \citep{chen2025parallel}, mixture-of-experts models route each token to a few experts \citep{shazeer2017outrageously,fedus2022switch}, and ensembles combine independent models \citep{lakshminarayanan2017simple}.
Lanes instead have separate weights, process every token and mix throughout.

On the scaling side, forecasting large runs from smaller ones is standard practice \citep{kaplan2020scaling,hoffmann2022training,openai2023gpt4,grattafiori2024llama3}, small proxy runs are used to anticipate training instabilities and rank data mixtures \citep{wortsman2024smallscale,magnusson2025datadecide}, and laws with an architectural count, like our lane law, exist for routed models \citep{clark2022unified,ludziejewski2024scaling}.
A single ray of tokens per parameter cannot separate the effects of parameters and data \citep{kricheli2026tpp}, so we fit and extrapolate only along one ray.

Hyperparameter transfer across width and depth \citep{yang2021tensor5,dey2025completep} is the closest analogue of our learning-rate transfer across lanes, which instead comes from the recipe's token-horizon correction (Appendix~\ref{app:lrmech}).

\section{Scaling with lanes}
\label{sec:method}

We model how loss changes with lane size and lane count, and use slices to transfer a learning rate, forecast final loss, and monitor a larger run.

\subsection{A scaling law in lane size and lane count}
Let a lane have $N$ non-embedding parameters, so that a model with $n$ lanes has about $nN$. 
On the lane grids we train every model on a fixed number of tokens per non-embedding parameter, $D = c\,nN$, so that the training compute is fixed by $N$ and $n$.
Along the lane axis we model the final loss as
\begin{equation}
L(N, n) = E + A N^{-\alpha} + B N^{-\delta} n^{-\beta},
\label{eq:f4}
\end{equation}
where the last term is the part of the loss that more lanes remove and $E$, $A$, $B$, $\alpha$, $\beta$ and $\delta$ are fitted. 
We call Eq.~\ref{eq:f4} the lane law. 
In this form, adding lanes lowers the loss toward $E + AN^{-\alpha}$, a floor set by the size of a lane. 
Along the size axis, where the lane shape grows with the dense model, we fit $L = E + A(x/x_0)^{-\alpha}$ to the estimated training compute $x$ \citep{kaplan2020scaling,hoffmann2022training}.
Appendix~\ref{app:arch} gives the compute estimate and the reference scale $x_0$.

\subsection{Transferring the learning rate across lanes}
\label{sec:lrmethod}
Tuning the peak learning rate on a small slice can reduce the computation needed to choose a rate for the full model.
At matched tokens per parameter, the target trains on more tokens than the slice, so the training recipe can recommend a different peak rate even when the lane shape is fixed.
Let $\eta_{\mathrm{ref}}(B,D)$ be the recipe's reference peak rate at batch size $B$ and token budget $D$, with subscripts $s$ and $t$ denoting the slice and target.
We tune a peak rate $\eta_s$ on the slice and transfer its multiplier relative to the reference rate.
\begin{align*}
r &= \frac{\eta_s}{\eta_{\mathrm{ref}}(B_s,D_s)}, \\
\eta_t &= r\,\eta_{\mathrm{ref}}(B_t,D_t).
\end{align*}
In our experiments, the reference rate for AdamH comes from Marin's Delphi suite \citep{marin2026delphi} and is given by Eq.~\ref{eq:lr_rule}.
Section~\ref{sec:lrtransfer} tests whether the multiplier transfers, and Appendix~\ref{app:lrmech} examines the role of the training horizon.

\subsection{Forecasting from a slice}
A slice provides a loss measurement at the target's lane shape.
We use a calibrated loss ratio to turn that measurement into a forecast for the full model.
Let $L_j(N)$ denote the final loss of a model with $j$ lanes, where $N$ is the per-lane non-embedding block parameter count (Appendix~\ref{app:arch}).

\paragraph{Calibration.}
For a slice with $s$ lanes and a target with $t$ lanes, we train both models at matched tokens per parameter on each calibration lane shape.
We fit an affine function of log lane size to the log loss ratios, using one pair of losses per calibration shape.
\[
\ln \frac{L_t(N)}{L_s(N)} \approx a + b \ln N.
\]

\paragraph{Forecast.}
Given a new target with lane size $N_\star$, we train a slice with the target's lane shape and tokens per parameter, then predict the target's final loss from the measured slice loss.
\begin{equation}
\hat L_t(N_\star) = L_s(N_\star)\exp\bigl(a+b\ln N_\star\bigr).
\label{eq:bt2_rule}
\end{equation}
We call Eq.~\ref{eq:bt2_rule} the slice rule.
The lane law provides a comparison forecast based on the calibration runs alone.
In our experiments, we forecast \bt{16} from \bt{2}, the smallest slice that exercises lane mixing.

\paragraph{Forecast uncertainty.}
We leave out each calibration width in turn, refit the ratio on the other widths, and forecast the omitted target from its measured slice loss.
The resulting leave-one-width-out errors provide an estimate of forecast uncertainty.

\subsection{De-risking a large run with forecasting and rehearsal}
\label{sec:derisk}
Algorithm~\ref{alg:derisk} combines a forecast made before training with a rehearsal that provides a reference during training.
The forecasting slice uses the target's lane shape and tokens per parameter.
The rehearsal follows the target's token sequence and training schedule, providing a reference for stability and for how much loss can improve over the remainder of training.
When the pre-run and in-flight forecasts diverge, the protocol compares their difference with a threshold that accounts for uncertainty in both.
Appendix~\ref{app:rehearsal} specifies the protocol settings, and Section~\ref{sec:forecast} evaluates the monitoring and stop rule.

\beginManuscriptFloat{algorithm}
\caption{De-risking a training run with slices.}
\label{alg:derisk}
\begin{algorithmic}[1]
\STATE \textbf{Learning rate.}
Set the recipe's peak rate, optionally transferring a slice multiplier (Section~\ref{sec:lrmethod}).
\STATE \textbf{Forecast.}
Train a two-lane slice at matched tokens per parameter and apply Eq.~\ref{eq:bt2_rule}.
\STATE \textbf{Rehearsal.}
Train a one-lane slice on the target's token sequence and schedule.
\STATE \textbf{Stability.}
Check the target's stability against the rehearsal (Appendix~\ref{app:rehearsal}).
\STATE \textbf{In-flight forecast.}
Update the loss forecast using the rehearsal (Eq.~\ref{eq:rehearsal_forecast}).
\STATE \textbf{Stop rule.}
Investigate if the forecasts differ by more than the threshold in Eq.~\ref{eq:stop_rule}.
\end{algorithmic}
\end{algorithm}

\FloatBarrier
\section{Experiments}
\label{sec:experiments}
In this section, we test the tools of Section~\ref{sec:method} on models with 76M to 4.5B non-embedding parameters.
After the setup, we examine scaling along both axes and learning-rate transfer on grids of lane counts, calibrate the
de-risking protocol on these grids and test it blind on our largest model, and finally compare batched and dense
transformers.

\begin{table*}[t]
\centering
\small
\caption{Final loss (nats) of the dense transformers and the BT-16 models at six scales, trained on the same tokens, and the BT-16's advantage in milli-nats and in equivalent dense training compute.}
\label{tab:ladder_compact}
\setbox0\hbox{\begin{tabular}{lrrrrrr}
\toprule
non-embedding parameters & layers & tokens & dense & BT-16 & BT-16 $-$ dense (mCE) & compute equivalent \\
\midrule
76M & 8 & 3.5B & 2.9539 & 2.9463 & $-$7.6 $\pm$ 0.3 & 4.1\% \\
185M & 11 & 6.3B & 2.7384 & 2.7326 & $-$5.8 $\pm$ 0.3 & 3.6\% \\
604M & 16 & 16.0B & 2.4750 & 2.4716 & $-$3.5 $\pm$ 0.4 & 2.8\% \\
1.4B & 21 & 33.4B & 2.3067 & 2.3023 & $-$4.4 $\pm$ 0.3 & 4.3\% \\
2.7B & 26 & 61.1B & 2.1845 & 2.1814 & $-$3.1 $\pm$ 0.3 & 3.6\% \\
4.5B & 30 & 98.5B & 2.0935 & 2.0898 & $-$3.7 $\pm$ 0.3 & 4.9\% \\
\bottomrule
\end{tabular}}%
\ifdim\wd0>\linewidth\resizebox{\linewidth}{!}{\box0}\else\hbox to\linewidth{\hss\box0\hss}\fi
\end{table*}

\beginManuscriptFloat{figure*}
\centering
\maybegraphic{width=0.84\textwidth}{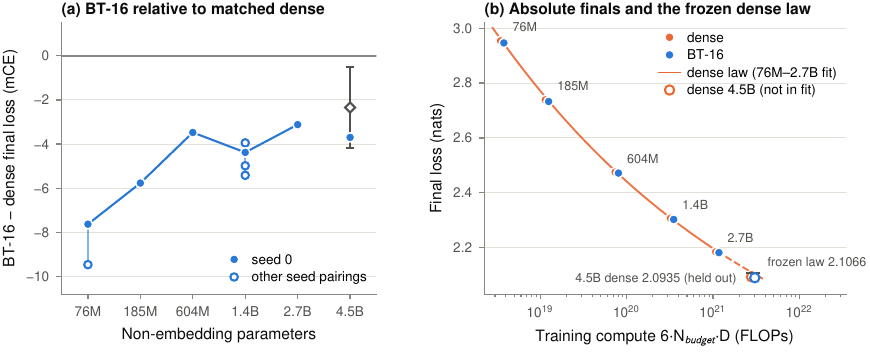}
\caption{\bt{16} against the matched dense model at six scales: (a) final loss difference in milli-nats (seed 0 and other
seed pairings); (b) final loss vs.\ training compute, with the dense law fitted on 76M--2.7B and the held-out 4.5B dense model.}
\label{fig:ladder_gap}
\end{figure*}

\subsection{Setup}
\label{sec:setup}
\textbf{Data and evaluation.}
All models train on ClimbMix \citep{diao2025climb} with the Llama 3 tokenizer
\citep{grattafiori2024llama3} in 4,096-token sequences, and are evaluated by next-token cross-entropy over 2,048 held-out
sequences; differences are reported in milli-nats (mCE, candidate minus reference).
Because model gaps are only a few
milli-nats, every ladder and forecast comparison uses fully annealed final checkpoints on all 2,048 sequences (earlier
diagnostic ablations in Appendix~\ref{app:ablations} used a validation prefix): before decay the \bt{16} lead is
1.3--2.8$\times$ its final value, and the first 128 validation sequences exhibit a 12--30~\mce{} upward bias.

\textbf{Recipe.}
Both architectures use the Delphi recipe of Section~\ref{sec:method} with four changes: the data above
instead of Delphi's mixture, attention heads of dimension 64 instead of 128, a fixed 20 training tokens per budget
parameter (non-embedding parameters plus the output layer), and a batch size that grows with the square root of the token
budget instead of Delphi's target of about $2^{16}$ steps.
Depth follows Delphi's rule.
Appendix~\ref{app:arch} lists every
value.

\textbf{Models.}
The ladder has six dense transformers with 76M to 4.5B non-embedding parameters (8 to 30 layers), each
paired with a \bt{16} at $k = 4$ trained on the same tokens in the same order (Table~\ref{tab:ladder_compact}).
To study
the lane axis, we take the lanes of the five smaller \bt{16} models, with 4.7M to 171M non-embedding parameters each, and
train each lane with $n = 1$ to 16 lanes at one fixed ratio of training tokens to non-embedding parameters, holding out
the largest lane.
We take the ratio from the 2.7B pair, so that the 16-lane model of the largest lane is the 2.7B
\bt{16} itself: its 61.1B training tokens are 20 per budget parameter of the dense model (2.73B non-embedding parameters
and a 0.33B output layer) and therefore 22.3 per non-embedding parameter of the \bt{16}.
We count only non-embedding
parameters on this grid because the output layer does not grow with the number of lanes; in the one-lane model of the smallest lane, it is about twenty
times larger than the lane.
For the blind test we train one \bt{2} slice of the 4.5B \bt{16}.

\subsection{Scaling along both axes}
\label{sec:axes}
\beginManuscriptFloat{figure*}
\centering
\maybegraphic{width=0.84\textwidth}{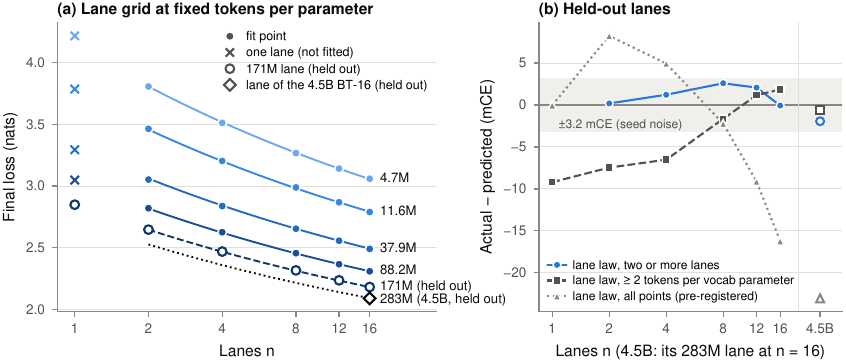}
\caption{The lane axis at 22.3 tokens per non-embedding parameter (so the 16-lane model of the 171M lane is the 2.7B
ladder \bt{16}; Section~\ref{sec:setup}).
(a) Final loss vs.\ lane count for four fitted lanes, the held-out 171M lane
and one 283M lane of the 4.5B \bt{16} (21.7 tokens/param), with Eq.~\ref{eq:f4} fitted to $n \ge 2$; one-lane runs
(crosses) are unfitted.
(b) Actual minus predicted loss on held-out lanes for this fit, a fit dropping runs below two
tokens per vocabulary parameter, and the pre-registered all-runs fit (first two and 4.5B post hoc).}
\label{fig:lane_grid_law}
\end{figure*}
\textbf{Loss falls with model size and lane count.}
Along the size axis, \bt{16} and dense follow similar smooth curves
in training compute, with \bt{16} a few milli-nats lower (Figure~\ref{fig:ladder_gap}).
Fitted to all six scales, the size law of Section~\ref{sec:method}
has nearly the same exponent for both, $\alpha = 0.119 \pm 0.008$ for \bt{16} and $0.121 \pm 0.008$ for dense.
Both
ladders also share the weakness of extrapolating along the size axis: a law fitted to the five smaller models misses the
4.5B model by 13 milli-nats for either architecture.

\textbf{Lane axis.}
Adding lanes lowers final loss monotonically at every lane size (Figure~\ref{fig:lane_grid_law}), and
16 lanes outperform 8 lanes at $k = 4$ across all five smaller ladder scales (Appendix~\ref{app:gridfits}).
Fitted to the
20 multi-lane runs ($n \ge 2$) of the four smaller lanes, the lane law (Eq.~\ref{eq:f4}) predicts the held-out 171M lane
within 2.6 milli-nats across $n = 2$ to 16 (1.6~\mce{} RMS) and the 283M lane of the 4.5B \bt{16} within 1.9 milli-nats,
even though the 4.5B model trains at 21.7 rather than 22.3 tokens per non-embedding parameter.
Excluding the unmixed
one-lane models (a post-hoc refinement of our initial all-runs fit, which drifted by 16 and 23 milli-nats on the 171M
and 4.5B lanes; Appendix~\ref{app:gridfits}) is necessary because $n = 1$ lacks lane mixing and sits off the multi-lane
trend.

\newcommand{\LearningRateFigure}{%
\beginManuscriptFloat{figure*}
\centering
\maybegraphic{width=0.84\textwidth}{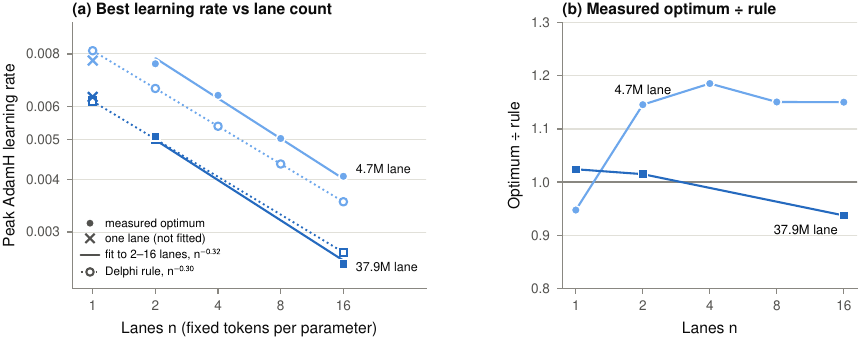}
\caption{Learning-rate transfer across lane counts at fixed tokens per parameter.
(a) The best peak AdamH learning rate
against lane count for two lane sizes, with the Delphi rule, $n^{-0.30}$ here (dotted), and the power law fitted to two or
more lanes, $n^{-0.32}$ (solid); one-lane models (crosses) are not fitted.
(b) The optimum divided by the rule.}
\label{fig:lr_transfer}
\end{figure*}%
}

\subsection{Learning-rate transfer}
\label{sec:lrtransfer}
\ifMetaPreprint\LearningRateFigure\fi
\textbf{Delphi tracks optimal rates with mixing.}
At fixed batch size and tokens per parameter, $D \propto n$,
so Eq.~\ref{eq:lr_rule} predicts $\eta \propto n^{-0.30}$ without fitting any lane-grid data
(Figure~\ref{fig:lr_transfer}, Appendix~\ref{app:lrmech}).
To test this prediction, we
bracketed peak learning rates from $0.5\times$ to $3.5\times$ the rule across lane counts for the 4.7M ($n = 2$ to 16)
and 38M ($n = 2, 16$) lanes and extracted each optimum from a quadratic fit in $\ln \eta$.
A shared power law
$\ln \eta^* = a_{\text{lane}} - c \ln n$ over multi-lane runs yields $c = 0.32 \pm 0.01$ ($0.30 \pm 0.01$ and $0.34$
separately), with every optimum within 3\% of the fit and 0.94--1.19$\times$ the rule.
Using the rule directly adds at
most 2.6 milli-nats, and a rate tuned on \bt{2} carries accurately to \bt{16} ($1.15\times$ vs.\ $1.15\times$ at 4.7M;
$1.01\times$ vs.\ $0.94\times$ at 38M).

This transfer has two boundary conditions.
First, as with the lane law, it applies to mixed models ($n \ge 2$, a post-hoc
exclusion): the unmixed 4.7M \bt{1} optimum lies 21\% below the multi-lane fit, pulling its per-lane exponent to
$0.24 \pm 0.04$, which overpredicts the 38M \bt{16} optimum ($1.23\times$ vs.\ $1.04\times$ from the rule and
$0.94\times$ measured).
Second, it requires matched tokens per parameter: when a one-lane model trains on the full 3.5B
tokens of the 76M \bt{16} (about 740 tokens/parameter), its optimal rate shifts to $\ge 3.5\times$ the rule, confirming that
the $n^{-0.30}$ scaling arises from the longer token horizon rather than lane count itself (Appendix~\ref{app:lrmech}).

\ifMetaPreprint\else\LearningRateFigure\fi

\ifMetaPreprint\FloatBarrier\fi
\subsection{De-risking with slices}
\label{sec:forecast}
\beginManuscriptFloat{figure*}
\centering
\maybegraphic{width=0.95\textwidth}{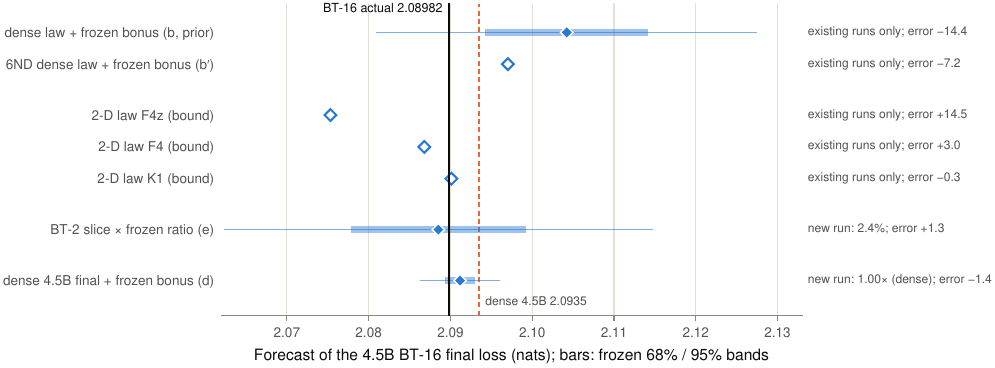}
\caption{Frozen forecasts of the 4.5B \bt{16} final loss with 68\% (thick) and 95\% (thin) bands, labelled by new
training compute, against the 4.5B \bt{16} actual (solid) and dense actual (dashed).
Unbanded rows were recorded as bounds.}
\label{fig:forecast_methods}
\end{figure*}

\ifMetaPreprint\else\begin{table*}[t]
\centering
\normalsize
\renewcommand{\arraystretch}{1.12}
\caption{Frozen point forecasts at 4.5B parameters.
Calibration and new-run computation are percentages of the
\bt{16} target's head-inclusive $6ND$ estimate.
Half-widths and signed errors are in milli-nats.
Errors are actual minus forecast.
Appendix~\ref{app:prereg}
defines each method and gives the frozen bounds, full bands, and run accounting.}
\label{tab:forecast_methods}
\begin{tabular*}{\linewidth}{@{\extracolsep{\fill}}lrrrrr@{}}
\toprule
Method & Calib. (\%) & New run (\%) & Forecast (nats) & 68\% half-width & Error (\mce{}) \\
\midrule
\multicolumn{6}{@{}l}{\textit{\bt{16} target, observed loss 2.08982 nats}} \\
\bt{2} slice (e) & 14 & 2.4 & 2.08853 & 10.7 & $+1.3$ \\
Budget prior (b) & 106 & 0 & 2.10422 & 10.0 & $-14.4$ \\
Non-emb.\ prior (b$'$) & 106 & 0 & 2.09702 & --- & $-7.2$ \\
Dense final + bonus (d) & 106 & 100 & 2.09118 & 1.8 & $-1.4$ \\
\addlinespace
\multicolumn{6}{@{}l}{\textit{Dense target, observed loss 2.09352 nats}} \\
Budget law (a) & 53 & 0 & 2.10656 & 10.5 & $-13.0$ \\
Non-emb.\ law (a$'$) & 53 & 0 & 2.09936 & 2.2 & $-5.8$ \\
\bottomrule
\end{tabular*}
\end{table*}
\fi

\textbf{Slices forecast loss and aid monitoring.}
We calibrate the slices of Algorithm~\ref{alg:derisk}
on the lane grids, test the monitor on known faults, and evaluate the frozen forecast at 4.5B.

\textbf{The forecasting slice.}
Calibrated on the \bt{2} and \bt{16} pairs of the four smaller lanes ($a = -0.32755$,
$b = 0.007002$), the slice rule of Eq.~\ref{eq:bt2_rule} achieves a leave-one-width-out RMS error of 9.5 milli-nats and
misses the 171M lane by 3.1 milli-nats in a retrospective check (as the 171M runs had already completed).
Four-seed
replicates of the two smallest lanes show that model error, rather than initialization noise, dominates: mean
leave-one-width-out errors are $+13.5 \pm 4.2$ and $-10.0 \pm 1.3$ milli-nats.
Comparable \bt{1} and \bt{4} rules err by
22.5 and 7.4 milli-nats RMS, confirming \bt{2} as the best accuracy--compute trade-off.
Moreover, final-loss seed spread
shrinks with lane count as $n^{-0.47 \pm 0.19}$, so the 16-lane target is less sensitive to initialization than its
slices (Appendix~\ref{app:gridfits}).

\ifMetaPreprint\begin{table*}[t]
\centering
\normalsize
\renewcommand{\arraystretch}{1.12}
\caption{Frozen point forecasts at 4.5B parameters.
Calibration and new-run computation are percentages of the
\bt{16} target's head-inclusive $6ND$ estimate.
Half-widths and signed errors are in milli-nats.
Errors are actual minus forecast.
Appendix~\ref{app:prereg}
defines each method and gives the frozen bounds, full bands, and run accounting.}
\label{tab:forecast_methods}
\begin{tabular*}{\linewidth}{@{\extracolsep{\fill}}lrrrrr@{}}
\toprule
Method & Calib. (\%) & New run (\%) & Forecast (nats) & 68\% half-width & Error (\mce{}) \\
\midrule
\multicolumn{6}{@{}l}{\textit{\bt{16} target, observed loss 2.08982 nats}} \\
\bt{2} slice (e) & 14 & 2.4 & 2.08853 & 10.7 & $+1.3$ \\
Budget prior (b) & 106 & 0 & 2.10422 & 10.0 & $-14.4$ \\
Non-emb.\ prior (b$'$) & 106 & 0 & 2.09702 & --- & $-7.2$ \\
Dense final + bonus (d) & 106 & 100 & 2.09118 & 1.8 & $-1.4$ \\
\addlinespace
\multicolumn{6}{@{}l}{\textit{Dense target, observed loss 2.09352 nats}} \\
Budget law (a) & 53 & 0 & 2.10656 & 10.5 & $-13.0$ \\
Non-emb.\ law (a$'$) & 53 & 0 & 2.09936 & 2.2 & $-5.8$ \\
\bottomrule
\end{tabular*}
\end{table*}
\fi

\beginManuscriptFloat[\CompactTablePlacement]{table}
\centering
\small
\caption{In-flight forecast RMS error (milli-nats) across five lane shapes at four fractions of training.
The correction for each width is fitted on the other four.}
\label{tab:inflight_summary}
\begin{tabular}{lrrrr}
\toprule
Reference & 30\% & 50\% & 70\% & 90\% \\
\midrule
No rehearsal & 7.2 & 22.2 & 26.6 & 18.4 \\
\bt{1} rehearsal & 13.3 & 3.4 & 2.2 & 3.0 \\
\bt{2} rehearsal & 12.4 & 6.0 & 1.7 & 2.2 \\
\bottomrule
\end{tabular}
\end{table}

\textbf{The rehearsal.}
A one-lane slice trains on the target's token sequence, schedule, and seed
(Appendix~\ref{app:rehearsal}).
Across the five smaller lane shapes, 90\% to 98\% of each multi-lane
model's loss spikes occur within one step of a \bt{1} spike, against under 1\% by chance.
Both rehearsals
improve in-flight forecasts from halfway through training (Table~\ref{tab:inflight_summary}).
The \bt{1} gives the lower error at halfway and the \bt{2} gives the lower error at the two later
checkpoints, using twice the lane computation.
For pre-run forecasting, the same-token \bt{2}
raises RMS error from 9.5 to 15.3 milli-nats relative to a slice trained at the target's tokens per parameter.

\textbf{Monitoring on known faults.}
Replaying Algorithm~\ref{alg:derisk} on 17 misconfigured runs (wrong learning rates
or sparser mixing, evaluated against rehearsals one scale below) shows that the monitor reliably catches large regressions
without false alarms.
Faults with $\ge 45$~\mce{} penalties are flagged by 20\% of training and 14--39~\mce{} faults by
30\%--90\%, whereas two of three small 4--9~\mce{} faults go unflagged.
This replay also motivates the combined stop
threshold of step 6: against a pre-run prior uncertain by 8--9~\mce{} RMS, the in-flight band alone false-alarmed on 8
of 12 healthy runs, whereas the combined band raised none.

\textbf{Pre-registered test at 4.5B.}
To test forecasting prospectively, we froze all 4.5B predictions while the \bt{16}
was one-third through training and scored them once after completion (Appendix~\ref{app:prereg},
Table~\ref{tab:forecast_methods}, Figure~\ref{fig:forecast_methods}).
The \bt{16} finished at 2.0898, 3.7 milli-nats
below the dense model (2.0935).
Using 2.4\% of target compute after 13.9\% reusable calibration, the \bt{2} slice
forecast 2.0885, an error of \textbf{1.3 milli-nats}, well inside its 68\% band of $\pm 10.7$.
By comparison, five-rung dense
scaling laws (0.53$\times$ target compute) missed the 4.5B dense model by 13.0 milli-nats under budget-parameter $6ND$
and 5.8 under non-embedding $6ND$, and adding the extrapolated \bt{16} advantage missed the \bt{16} by 14.4 and 7.2
milli-nats.
Because the slice's band is much wider than its miss, a single target confirms accuracy here rather than
tight uncertainty calibration.

\textbf{Computation for forecasting and rehearsal.}
Under the head-inclusive $6ND$ estimate,
the 4.5B workflow uses 13.9\% of one target run for reusable calibration, 2.4\% for the new \bt{2}
forecasting slice, and 13.7\% for the \bt{1} rehearsal.
The two new slices therefore use 16.1\% of the
target's computation after calibration.
Counting calibration and both slices gives about 30\% of one
target run (Appendix~\ref{app:prereg}).

\textbf{Monitoring the 4.5B run.}
We likewise tested whether Algorithm~\ref{alg:derisk} tracks the healthy 4.5B target
without false alarms, training its \bt{1} rehearsal after the target (6\% of target non-embedding compute, 14\% with the
output head) with its analysis frozen before its first evaluation.
The stability gate passed cleanly: 93\% of \bt{16}
spikes fell within one step of a rehearsal spike, and the median gradient-norm ratio was 0.41 (against 0.45 predicted).
In-flight forecasts erred by $+6.1$, $-2.1$, $-8.1$ and $-8.4$ milli-nats at 30\%, 50\%, 70\% and 90\% of training
(outside the 68\% band late in the run, inside the 95\% band), and the combined stop rule triggered zero false alarms
across all 125 evaluations after 50\% of training.

\subsection{Comparison with dense transformers}
\label{sec:quality}
\textbf{\bt{16} lowers matched-token loss.}
The dense comparisons hold non-embedding parameters,
data, and tokens fixed.
The gaps from 76M to 4.5B are 7.6, 5.8, 3.5, 4.4, 3.1, and 3.7 milli-nats (Table~\ref{tab:ladder_compact},
Figure~\ref{fig:ladder_gap}).
By the dense size law, these gaps are worth 2.8\% to 4.9\% of training compute.
Every
pairing of seeds we trained favours \bt{16}, and the advantage carries over to held-out corpora: pooled over the six
scales with an error that includes seed noise, the \bt{16} is ahead by $3.7 \pm 0.7$ milli-nats on Paloma's C4 split
\citep{magnusson2024paloma} and by $5.3 \pm 1.3$ on WikiText-2 \citep{merity2016pointer}.
Zero-shot accuracies across
six tasks and five-shot MMLU show no detectable difference, as expected for gaps of a few milli-nats
(Appendix~\ref{app:downstream}).

\textbf{Schedule and depth.}
Lengthening linear decay to about 40\% helps both architectures and narrows the lead slightly
(from 7.6 to 5.9~\mce{} at 76M and from 3.5 to 2.5~\mce{} at 604M), because the dense model carries slightly more
learning-rate noise before decay (Appendix~\ref{app:robust}).
The depth screens at 185M and 604M hold residual width and training tokens fixed and adjust head counts and FFN
widths to match parameters (Table~\ref{tab:depth_grid_clean}).
Among the tested shapes, \bt{8} with 25 layers gives the lowest loss at 185M.
At 604M, dense with 40 layers leads
\bt{4} at the same depth by 0.5~\mce{}.
The \bt{16} peaks at 19 and 28 layers, respectively, where each lane has one head.
Its best screened shapes trail
the best screened dense models by 4.5 and 2.7~\mce{} (Appendix~\ref{app:depth_time}).

\beginManuscriptFloat[\CompactTablePlacement]{table}
\centering
\small
\setlength{\tabcolsep}{3pt}
\caption{Validation cross-entropy (nats) across depths at matched non-embedding parameters and training tokens (seed 0).
The baseline depths are 11 layers at 185M and 16 layers at 604M.}
\label{tab:depth_grid_clean}
\begin{tabular}{lrrrrr}
\toprule
Scale & Layers & Dense & \bt{4} & \bt{8} & \bt{16} \\
\midrule
185M &  8 & 2.7536 & 2.7536 & 2.7481 & 2.7491 \\
     & 11 & 2.7384 & 2.7369 & 2.7343 & 2.7322 \\
     & 19 & 2.7221 & 2.7222 & 2.7241 & 2.7232 \\
     & 25 & 2.7187 & 2.7133 & 2.7128 & 2.7351 \\
\midrule
604M & 12 & 2.4857 & 2.4834 & 2.4821 & 2.4787 \\
     & 16 & 2.4753 & 2.4745 & 2.4725 & 2.4735 \\
     & 28 & 2.4639 & 2.4642 & 2.4629 & 2.4616 \\
     & 40 & 2.4589 & 2.4594 & 2.4631 & 2.4634 \\
\bottomrule
\end{tabular}
\end{table}

\textbf{Matched accelerator time.}
On GB200s at 76M, the best tested dense model completes 27\% more updates
than the best tested batched model at approximately the same steady GPU time (Table~\ref{tab:matched_time_summary}).
Across ten paired seeds, dense leads by \textbf{32.7~\mce{}} (Bonferroni-corrected 95\% paired interval 29.3--36.0~\mce{}).
Each shape uses its own update budget, chosen to stay within $-0.5\%$ to $+1.3\%$ of the reference \bt{2}'s steady GPU time.
Across the eight configurations, every dense shape leads every batched shape, with gaps of 24.1--59.5~\mce{}
(Appendix~\ref{app:depth_time}). Exploring further optimizations---similar to the track parallelism in~\cite{wang2026parallel}---to reduce GPU step time is left for future work.

\beginManuscriptFloat[\CompactTablePlacement]{table}
\centering
\small
\caption{Best tested dense and batched configurations at matched steady GPU time.
Both have 16 layers
and about 76M non-embedding parameters.
Loss is mean cross-entropy across ten paired seeds.}
\label{tab:matched_time_summary}
\begin{tabular}{lrrr}
\toprule
Model & Updates & GPU-hours & Loss (nats) \\
\midrule
Dense & 67,307 & 14.72 & \textbf{2.8953} \\
\bt{2} & 53,105 & 14.80 & 2.9280 \\
\bottomrule
\end{tabular}
\end{table}

\FloatBarrier
\endgroup
\section{Conclusion and future work}
\label{sec:conclusion}

In this paper, we presented batched transformers, which build a large model from narrow lanes that mix after every
sublayer.
Lane count gives a second scaling axis, learning rates transfer across lane counts with the recipe's rule, a
two-lane slice forecasts the full model from its lane size, and a one-lane slice rehearses its run.
In a blind test at
4.5B parameters, the slice forecast final loss within 1.3 milli-nats (68\% band $\pm 10.7$) using 2.4\% of target
compute after 14\% reusable calibration, and \bt{16} matched or beat dense at matched tokens across all scales.

Our study has three main limitations.
First, all experiments use one data mixture near 20 tokens per parameter, with
multi-seed replication on three ladder scales.
Second, the protocol was calibrated on lanes up to 171M parameters and
tested prospectively on one 283M-lane target, with its rehearsal trained after the target; its error bars therefore
remain uncalibrated across multiple targets, and monitoring does not detect regressions of a few milli-nats.
Third, our
quality comparisons match tokens rather than accelerator time, where narrow lanes currently incur lower hardware
utilization.

Addressing these limitations points to three clear directions for future work: testing across wider lanes, data mixtures, and token budgets to assess forecast accuracy and calibration; running matched single-stream controls with prospective rehearsals to validate the protocol's practical advantage; and developing fused lane kernels to narrow the GPU time gap.

\bibliographystyle{assets/plainnat}
\bibliography{refs}

\par\bigskip
\appendix
\PreprintAppendixLayout
\section{Architecture and recipe details}
\label{app:arch}

This appendix gives the details of the lane block and the mixer, the shapes and computational costs of the models, the optimizer and
schedule, the initialization, the data, the lane grids and the evaluation runs.

\subsection{The lane block}
Each lane is a decoder block in the style of Qwen3 \citep{yang2025qwen3}, the dense architecture of the recipe.
An RMSNorm \citep{zhang2019root} with $\epsilon = 10^{-5}$ precedes each sublayer.
Attention is causal multi-head
attention with 64-dimensional heads and as many key and value heads as query heads, a learned RMSNorm on queries and keys
\citep{henry2020query,dehghani2023scaling}, and rotary position embeddings \citep{su2021roformer} with base 500,000 and
the Llama 3 frequency scaling.
The FFN is a three-matrix SwiGLU network \citep{shazeer2020glu}.
No layer has biases, and
the input embedding and the output head are separate matrices.
Attention runs over the whole 4,096-token training sequence and is not blocked at document boundaries.
The dense baseline is the same block with one stream, $H = d/64$ heads and FFN width $4d$.
Substituting these dimensions into the weight count in Section~\ref{sec:densematch} gives
\[
P_{\mathrm{dense}}^{\mathrm{mat}} = Ld\bigl(4d+3(4d)\bigr)=16Ld^2.
\]

\subsection{The mixer}
Each layer has two logit matrices $Z \in \mathbb{R}^{n \times n}$, one for the mix after attention and one for the
mix after the FFN.
The Sinkhorn iteration runs in log space in 32-bit floating point.
Each of its 20 iterations
first subtracts the log-sum-exp over source lanes, which normalizes the rows, and then subtracts the log-sum-exp
over destination lanes, which normalizes the columns.
$M$ is the exponential of the result.
Because the column step
comes last, the columns of $M$ sum to one up to rounding, and the rows sum to one up to the residual of 20
iterations.
$M$ is cast to the compute precision before it multiplies the lane states.
The FFN mix of the last layer is not applied, because the readout averages the lanes and a matrix whose columns sum
to one does not change their average.
Its logits are allocated and counted but receive no gradient.
The logits are initialized to $\log\bigl((1-\alpha)I + \tfrac{\alpha}{n}\mathbf{1}\mathbf{1}^{\top}\bigr)$ with
$\alpha = 0.7$.
For $n = 16$ this keeps 0.34375 of each lane's own state and takes 0.04375 from each other lane.
The mixers add $2Ln^2$ allocated parameters, at most 15,360 in our models, and $(4L - 2)n^2d'$ applied forward FLOPs per token, which is
0.8\% to 1.4\% of the \bt{16}'s forward FLOPs across the ladder (Table~\ref{tab:shapes}).

\subsection{Shapes, parameter counts and per-token computational cost}
Table~\ref{tab:shapes} lists the dense and \bt{16} shapes at every scale.
We name each pair by the dense model's
non-embedding parameter count.
The depth of a model of width $d$ follows the recipe's depth rule,
$L = \mathrm{round}\bigl(d / (64 + 4\log_2 d - 9)\bigr)$, which gives 8, 11, 16, 21, 26 and 30 layers.
Non-embedding parameters are all parameters
except the input embedding and the output head.
They include the normalization gains (also those of queries and
keys) and the mixing logits.
The budget count that sets the number of training tokens is the non-embedding count
plus the output head.
For the size-axis fits, we estimate training FLOPs as $x = 6N_{\mathrm b}D$, where $N_{\mathrm b}$
is this budget count and $D$ is the number of training tokens.
The reference compute $x_0$ in the fit is $10^{20}$ FLOPs.
Where 16 divides the dense head count $H$, the \bt{16} lanes have the dense width and the
16 lanes together have exactly the dense model's heads and FFN units.
Elsewhere each lane rounds its heads up to
$\lceil H/16 \rceil$ and narrows its width so that the non-embedding counts match.
The registry that defines the
models rejects any arm whose non-embedding count differs from the dense model's by more than 0.6\%.
The lanes of the lane grids in Section~\ref{sec:setup} are the \bt{16} lanes of the five smaller models.
One lane has
4.7M non-embedding parameters in the 76M model, 11.6M in the 185M model, 37.9M in the 604M model, 88.2M in the 1.4B
model, 171M in the 2.7B model and 283M in the 4.5B model, and we name the lanes by these counts.

\begin{table}[h]
\centering
\small
\setlength{\tabcolsep}{4pt}
\caption{Dense and \bt{16} ($k = 4$) shapes.
Each pair is named by the dense model's non-embedding parameter count.
$d$ is the dense width, $L$ the depth and $H$ the dense head count (dense FFN width $4d$).
Each \bt{16} lane has
width $d'$, $h'$ heads of dimension 64 and FFN width $f'$, and $k = 16f'/d'$.
The gap is the \bt{16}'s non-embedding
count relative to dense.
The last column is the \bt{16}'s forward FLOPs per token divided by the dense model's,
counting two FLOPs per multiply-add and the attention map over 4,096 tokens.}
\label{tab:shapes}
\setbox0\hbox{\begin{tabular}{lrrrrrrrrrrr}
\toprule
model & $d$ & $L$ & $H$ & $h'$ & $d'$ & $f'$ & $k$ & non-emb.\ dense & non-emb.\ \bt{16} & gap & FLOPs ratio \\
\midrule
76M  &   768 &  8 & 12 & 1 &   728 & 184 & 4.04 &    75,511,552 &    75,500,248 & $-0.015\%$ & 1.065 \\
185M & 1,024 & 11 & 16 & 1 & 1,024 & 256 & 4.00 &   184,574,336 &   184,939,008 & $+0.198\%$ & 1.014 \\
604M & 1,536 & 16 & 24 & 2 & 1,464 & 368 & 4.02 &   604,032,512 &   606,442,936 & $+0.399\%$ & 1.072 \\
1.4B & 2,048 & 21 & 32 & 2 & 2,048 & 512 & 4.00 & 1,409,376,896 & 1,410,718,208 & $+0.095\%$ & 1.011 \\
2.7B & 2,560 & 26 & 40 & 3 & 2,488 & 624 & 4.01 & 2,726,436,608 & 2,734,560,184 & $+0.298\%$ & 1.039 \\
4.5B & 3,072 & 30 & 48 & 3 & 3,072 & 768 & 4.00 & 4,530,039,552 & 4,532,877,312 & $+0.063\%$ & 1.008 \\
\bottomrule
\end{tabular}}%
\ifdim\wd0>\linewidth\resizebox{\linewidth}{!}{\box0}\else\box0\fi
\end{table}

The non-embedding parameter counts differ by at most 0.4\% across the ladder (Table~\ref{tab:shapes}).
At the three scales where rounding narrows the lanes (76M, 604M, and 2.7B), we also train single-stream controls
with the \bt{16}'s residual width, total head count, and non-embedding parameter count.
These controls finish within one milli-nat of their canonical dense baselines, with loss differences of
$-1.0$, $-0.1$, and $+0.1$~\mce{}, respectively.

The \bt{16} uses 0.8\% to 7.2\% more forward FLOPs per token than the dense model (Table~\ref{tab:shapes}).
The
mixing accounts for about one percentage point of this at every scale.
At 185M, 1.4B and 4.5B the weight matrices
of the two models have the same total size.
At 76M, 604M and 2.7B the rounded-up heads
add net non-mixer FLOPs overhead of 5.2\%, 6.0\% and 3.0\% over the dense model.
The $6ND$ accounting of
Section~\ref{sec:setup} counts neither.

\subsection{Optimizer, schedule and loss}
The optimizer is AdamH, a hyperball optimizer developed in Marin \citep{marin2026delphi,wen2026fantasticpretrainingoptimizersii}.
For a weight matrix $W$ with Adam
direction $u = \hat m / (\sqrt{\hat v} + \epsilon)$, where $\hat m$ and $\hat v$ are the bias-corrected moment
estimates, AdamH takes the step $W' = W - \eta\, u\, \|W\|_F / \|u\|_F$ and then rescales,
$W \leftarrow W' \|W\|_F / \|W'\|_F$.
Every matrix therefore keeps its initial Frobenius norm, and there is
no weight decay.
In the dense model each layer's matrix keeps its own norm.
In a \model{} each lane's matrix in each layer keeps its
own norm, so mixing cannot move weight norm from one lane to another.
AdamH trains the attention and FFN matrices and the output head.
Plain Adam trains the input embedding, all
normalization gains and the mixing logits, with its own peak learning rate.
Both groups use $\beta_1 = 0.9$, clip
their gradients separately to a global norm of 0.1 and follow the same schedule, a linear warmup over the first
10\% of steps, a constant phase and a linear decay to zero over the last 20\%.
The peak learning rates, $\beta_2$ and $\epsilon$ follow the recipe's rules for a batch of $B$ sequences of 4,096
tokens and $D$ training tokens,
\begin{align}
\eta_{\mathrm{AdamH}} &= \min\bigl(0.01,\ 0.0063\,\sqrt{B/64}\,(2.5\times10^{9}/D)^{0.3}\bigr), &
\eta_{\mathrm{Adam}} &= \min\bigl(0.01,\ 6.56\times10^{-4}\,\sqrt{r}\bigr),\label{eq:lr_rule}\\
\beta_2 &= \min\bigl(0.9999,\ \max(0.9,\ 0.9999^{B/64})\bigr), &
\epsilon &= 1.85\times10^{-8}/\sqrt{r},\notag
\end{align}
with $r = (B/64)(2.5\times10^{9}/D)$.
At fixed batch size and tokens per parameter, $D \propto n$, so before caps
$\eta_{\mathrm{AdamH}} \propto n^{-0.3}$ and $\eta_{\mathrm{Adam}} \propto n^{-0.5}$.
The batch grows with the square
root of the token budget from 16 sequences at 76M and is rounded to a size that the device layout divides, which gives
96 sequences rather than 85 at 4.5B.
Table~\ref{tab:recipe} gives the values at each scale.
The loss adds a z-loss \citep{chowdhery2022palm} with weight
$10^{-7}$ on the log-partition function.
Parameters are stored in 32-bit floating point and the forward
and backward passes compute in bfloat16.

\begin{table}[h]
\centering
\small
\setlength{\tabcolsep}{4pt}
\caption{Training recipe at each scale.
The dense model and the \bt{16} of a scale use these values.
Tokens are 20 per
dense budget parameter rounded up to whole batches; the \bt{16} trains on the same tokens, which is the stated number
of tokens per \bt{16} non-embedding parameter.}
\label{tab:recipe}
\setbox0\hbox{\begin{tabular}{lrrrrrrrrr}
\toprule
model & batch & steps & tokens & dense budget params & tokens per \bt{16} non-emb.\ param & $\eta_{\mathrm{AdamH}}$
  & $\eta_{\mathrm{Adam}}$ & $\beta_2$ & $\epsilon$ \\
\midrule
76M  & 16 &  53,105 &  3,480,289,280 &   174,012,160 & 46.1 & $2.85\times10^{-3}$ & $2.78\times10^{-4}$ & 0.9999  & $4.37\times10^{-8}$ \\
185M & 24 &  64,272 &  6,318,194,688 &   315,908,480 & 34.2 & $2.92\times10^{-3}$ & $2.53\times10^{-4}$ & 0.9999  & $4.80\times10^{-8}$ \\
604M & 32 & 122,229 & 16,020,799,488 &   801,033,728 & 26.4 & $2.55\times10^{-3}$ & $1.83\times10^{-4}$ & 0.9999  & $6.62\times10^{-8}$ \\
1.4B & 64 & 127,568 & 33,441,185,792 & 1,672,045,184 & 23.7 & $2.89\times10^{-3}$ & $1.79\times10^{-4}$ & 0.9999  & $6.77\times10^{-8}$ \\
2.7B & 96 & 155,376 & 61,096,329,216 & 3,054,771,968 & 22.3 & $2.96\times10^{-3}$ & $1.63\times10^{-4}$ & 0.99985 & $7.47\times10^{-8}$ \\
4.5B & 96 & 250,450 & 98,480,947,200 & 4,924,041,984 & 21.7 & $2.56\times10^{-3}$ & $1.28\times10^{-4}$ & 0.99985 & $9.48\times10^{-8}$ \\
\bottomrule
\end{tabular}}%
\ifdim\wd0>\linewidth\resizebox{\linewidth}{!}{\box0}\else\box0\fi
\end{table}

\subsection{Initialization}
Weight matrices are drawn from a normal distribution truncated to $[-3, 3]$ and scaled by $1/\sqrt{\text{fan-in}}$.
The embedding is drawn the same way and scaled by $1/d'$.
The output head reuses the embedding's random draw with
its own scale of $1/\sqrt{d'}$, so the two tables start proportional to each other but are trained separately.
Every lane draws its weights with its own random key, so no two lanes start equal.
Normalization gains use the
library's default initialization.
Because AdamH preserves matrix norms, these initial scales fix the norms of all
weight matrices for the whole run.

\subsection{Data}
The training stream is a public shuffled copy of ClimbMix.
Its documents are tokenized without special tokens,
each document is followed by an end-of-sequence token, and the documents are concatenated in the order of the
copy's first shards.
Every run reads this stream from its start in consecutive 4,096-token sequences, without
further shuffling, so the dense model and the \bt{16} of a scale see identical batches.
The 4.5B models need more tokens than the stream used up to 2.7B.
They read a longer stream whose first 62.3B tokens
are identical to that stream.
The validation set is the first 8,388,608 tokens (2,048 sequences) of a separate shard that no training stream
uses.

\subsection{Lane grids and the 4.5B slice}
In the iso-token grid, every run of a lane uses the batch, steps, tokens and learning rates of the ladder model that
the lane comes from, at every lane count.
In the fixed-tokens-per-parameter grid, every run trains on $c = 22.342$
tokens per non-embedding parameter, keeps the batch of that ladder model and takes its learning rates from the rules
above at its own number of tokens.
Runs range from 1,609 steps (the 4.7M lane, $n = 1$) to 120,234 steps (the 88.2M
lane, $n = 16$).
Only the 16-lane run of the 171M lane is also a ladder run, the 2.7B \bt{16}.
The \bt{2} slice of the 4.5B \bt{16} has two of its 283M lanes and 566.6M non-embedding parameters.
It trains on
12.31B tokens (31,306 steps at batch 96), which is 21.726 tokens per non-embedding parameter, the same ratio as the
\bt{16} to four digits.
Its peak learning rates are $4.78\times10^{-3}$ (AdamH) and $3.62\times10^{-4}$ (Adam).
It
reads the same token stream from the start and is evaluated on all 2,048 validation sequences.

\section{Design ablations}
\label{app:ablations}

This appendix reports the experiments behind three design choices: a learned doubly stochastic mix rather than a
learned scalar mix, its initialization, and mixing after every sublayer rather than less often.

\subsection{Sinkhorn mixing against a learned scalar mix}
Before adopting Sinkhorn mixing we compared it with a simpler mixer that moves each lane toward the lane mean,
$h_i \leftarrow (1 - \alpha) h_i + \alpha \bar h$, with one learned $\alpha$ per sublayer initialized at 0.3.
Both mixers
preserve the lane mean.
The comparison used an earlier lane-count study at the parameter budget of the 76M dense model
(8 layers; 3, 4, 6 and 12 lanes at $k = 8$, two seeds each), in which everything except the mixer was copied from the
scalar run with the same lane count and seed, and the Sinkhorn logits started at the equivalent matrix
$(1-0.3)I + 0.3\,\mathbf{1}\mathbf{1}^{\top}/n$.
Over seven finished seed-matched pairs, Sinkhorn mixing lowered the final loss by $3.9 \pm 1.1$~\mce{} ($p = 0.015$).
The
gain grew with lane count, from 0.5~\mce{} at 3 lanes to 3.6, 4.9 and 8.0~\mce{} at 4, 6 and 12 lanes, or 3.5~\mce{} per
doubling ($p < 0.001$).
A follow-up at the budget of the 185M dense model (4, 8 and 16 lanes at $k = 8$ and 16 lanes at
$k = 16$, two seeds each)
found a gain of $8.3 \pm 1.5$~\mce{} over eight pairs ($p = 0.001$).
These runs used the trainer's evaluation on a fixed
prefix of the validation set, the same prefix for both runs of a pair, and an earlier version of the recipe.

\subsection{Initialization of the mixer}
We varied the initial $\alpha$ of the Sinkhorn mix in the same earlier setup ($k = 8$, two seeds per value), comparing
each run with the run of the same seed at $\alpha = 0.3$ (Table~\ref{tab:alpha_init}).
With 12 lanes, starting the mix
closer to uniform helped: initial values of 0.5 and 0.7 lowered the final loss by 5.0 and 7.4~\mce{}, against a standard
error of about 2.6~\mce{} for a two-seed mean.
With 4 lanes they made no difference within noise, and $\alpha = 0.9$ was
worse for both seeds.
We use $\alpha = 0.7$ throughout.

\begin{table}[h]
\centering
\small
\caption{Initialization of the Sinkhorn mix in the earlier lane-count study (parameter budget of the 76M dense model,
$k = 8$): final loss minus the run of the same seed at $\alpha = 0.3$, in \mce{}, from the trainer's evaluation on a
fixed prefix of the validation set.
The standard error of a two-seed mean is about 2.6~\mce{}; a rerun of the
12-lane run at $\alpha = 0.3$ differed by 0.8~\mce{}.}
\label{tab:alpha_init}
\begin{tabular}{lrrrrrr}
\toprule
 & \multicolumn{3}{c}{12 lanes} & \multicolumn{3}{c}{4 lanes} \\
\cmidrule(lr){2-4}\cmidrule(lr){5-7}
initial $\alpha$ & seed 0 & seed 1 & mean & seed 0 & seed 1 & mean \\
\midrule
0.03 & $+2.2$ & $-1.6$ & $+0.3$ & --- & --- & --- \\
0.1 & $-0.5$ & $-2.6$ & $-1.5$ & --- & --- & --- \\
0.5 & $-3.8$ & $-6.2$ & $-5.0$ & --- & --- & --- \\
0.55 & --- & --- & --- & $-3.9$ & $+4.9$ & $+0.5$ \\
0.7 & $-3.1$ & $-11.7$ & $-7.4$ & $-0.5$ & $+3.9$ & $+1.7$ \\
0.9 & $+2.7$ & $-3.8$ & $-0.5$ & $+4.8$ & $+6.5$ & $+5.6$ \\
\bottomrule
\end{tabular}
\end{table}

\newcommand{\MixingFrequencyFigure}{%
\begin{figure}[ht]
\centering
\maybegraphic{width=0.6\linewidth}{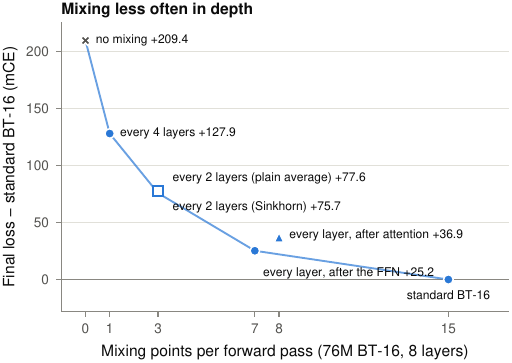}
\caption{Mixing less often in depth in the 76M \bt{16}: final loss minus the standard model (15 mixing points) against the number
of mixing points per forward pass, all from scratch with the same seed, data and learning rate.}
\label{fig:mixing_frequency}
\end{figure}%
}

\subsection{How often to mix}
Mixing after every sublayer adds $2Ln^2$ parameters and about one percent of the forward computation
(Appendix~\ref{app:arch}).
We tested whether mixing less often in depth works as well, as Parallel Track Transformers do
by combining tracks every 2 to 8 layers \citep{wang2026parallel}.
Starting from the standard 76M \bt{16}, whose
8 layers have 15 mixing points, we trained from scratch, with the same seed, data and learning rate, models that mix
once per layer after the FFN (7 points) or after attention (8 points), every 2 layers (3 points, with a learned Sinkhorn
mix or a plain lane average), every 4 layers (1 point), and never (Figure~\ref{fig:mixing_frequency}).
\ifMetaPreprint
  \par
  \MixingFrequencyFigure
\fi
Every sparser
pattern is clearly worse: by $25.2 \pm 0.3$, $36.9$, $75.7$, $77.6$, $127.9$ and $209.4$~\mce{}.
Each removed mixing point
increases loss, and after the FFN is the better place for a single mix per layer.
With only three mixing points a learned
Sinkhorn mix is no better than a plain average.
Retuning the learning rate does not rescue the best sparse pattern: 0.7
and 1.4 times the recipe rate end 39.4 and 28.7~\mce{} behind the standard \bt{16}, against 25.2 at the recipe rate.
A
pre-registered rule stopped the study at this size.
This result concerns loss at 8 layers and 76M non-embedding parameters,
while Parallel Track Transformers report downstream results at 6B to 30B parameters, so we read the two as
complementary.

\ifMetaPreprint\else\MixingFrequencyFigure\fi

\FloatBarrier
\section{Why the learning rate falls with lane count}
\label{app:lrmech}

On the fixed-tokens-per-parameter grid the best peak learning rate falls with lane count (Section~\ref{sec:lrtransfer}).
Two
explanations are possible.
More lanes could need a smaller rate for their own sake, or more lanes could simply train on
more tokens, since tokens grow with parameters on this grid, and longer training prefers a smaller rate.

Table~\ref{tab:lr_transfer} lists the learning-rate brackets behind Section~\ref{sec:lrtransfer}.

\begin{table*}[t]
\centering
\small
\caption{Learning-rate brackets on the fixed-tokens-per-parameter grid (all 2,048 sequences).
Multipliers scale the rule's peak learning rates of all optimizer groups; the optimum is a least-squares parabola in the log learning rate.
Lanes are named by their non-embedding parameters.}
\label{tab:lr_transfer}
\setbox0\hbox{\begin{tabular}{lrrrlrrl}
\toprule
lane & lanes n & tokens & rule AdamH peak & other multipliers (mCE vs the rule run) & optimum (LS parabola, 0.7--2$\times$) & optimal peak & best measured (gain) \\
\midrule
4.7M & 1 & 0.105B & 0.00814 & 0.5$\times$ +131.9, 0.7$\times$ +10.9, 1.4$\times$ +18.4, 2$\times$ +70.7, 3.5$\times$ +254.4 & 0.95$\times$ & 0.00771 & 1$\times$ (+0.0) \\
4.7M & 2 & 0.211B & 0.00661 & 0.7$\times$ +35.6, 1.4$\times$ $-$2.6, 2$\times$ +49.6 & 1.15$\times$ & 0.00758 & 1.4$\times$ ($-$2.6) \\
4.7M & 4 & 0.422B & 0.00537 & 0.7$\times$ +32.2, 1.4$\times$ $-$0.7, 2$\times$ +31.9 & 1.19$\times$ & 0.00637 & 1.4$\times$ ($-$0.7) \\
4.7M & 8 & 0.843B & 0.00436 & 0.7$\times$ +21.7, 1.4$\times$ +2.4, 2$\times$ +27.0 & 1.15$\times$ & 0.00502 & 1$\times$ (+0.0) \\
4.7M & 16 & 1.69B & 0.00354 & 0.7$\times$ +16.7, 1.4$\times$ +1.4 & 1.15$\times$ & 0.00408 & 1$\times$ (+0.0) \\
37.9M & 1 & 0.847B & 0.00616 & 0.7$\times$ +13.1, 1.4$\times$ +6.2, 2$\times$ +48.8, 3.5$\times$ +167.6 & 1.02$\times$ & 0.00631 & 1$\times$ (+0.0) \\
37.9M & 2 & 1.69B & 0.00501 & 0.7$\times$ +12.1, 1.4$\times$ +9.1 & 1.01$\times$ & 0.00508 & 1$\times$ (+0.0) \\
37.9M & 16 & 13.5B & 0.00268 & 0.7$\times$ +4.7, 1.4$\times$ +9.0 & 0.94$\times$ & 0.00251 & 1$\times$ (+0.0) \\
\bottomrule
\end{tabular}}%
\ifdim\wd0>\linewidth\resizebox{\linewidth}{!}{\box0}\else\hbox to\linewidth{\hss\box0\hss}\fi
\end{table*}

\paragraph{The horizon explains it.}
We separated the two by training a one-lane model of the 4.7M lane on the token budgets of the 4-lane and 16-lane runs, with the
same batch and schedule shape, and bracketing its learning rate.
Across the three budgets the one-lane optimum falls as
the number of tokens to the power $-0.205$.
At a fixed budget the lane count barely matters: the 4-lane and 16-lane optima
are 1.13 and 0.93 times the one-lane optimum on the same tokens.
The lane count's own contribution to the exponent is
therefore close to zero ($0.04$ by difference, $-0.001$ by a joint fit), and the fall of this lane's optimum along the
grid, $n^{-0.243}$ with its one-lane model included, is almost all horizon.
The recipe's token exponent of $0.3$ captures
the same effect, which is why its rule transfers across lane counts.

\paragraph{Very long horizons.}
The rule's token exponent stops being enough when a small model trains on very many tokens per parameter.
A one-lane
model trained on all 3.5B tokens of the 76M \bt{16}, about 740 tokens per parameter, prefers 3.5 times the rule or more.
Raising only the rate of the plain-Adam group, the input embedding and the normalization gains, gives most of that gain,
so at such horizons it is the recipe's rate for these parameters that is too low (Appendix~\ref{app:robust}).

\paragraph{Curvature does not predict the exponent.}
A maximal-update argument would set the learning rate inversely to the sharpness of the loss.
The largest Hessian
eigenvalue, measured in units of one optimizer step at the final checkpoints of the five runs of the 4.7M lane, predicts an exponent
of $0.48 \pm 0.10$, twice the measured $0.24$.
Sharpness adapts to the rate a run trains with, so it is a poor guide for
setting the rate.

\paragraph{Per-lane gradients and the sharpest direction.}
Each lane of a 16-lane model receives a smaller gradient than the one-lane model of the same lane: the median ratio over
weight matrices is 0.24 for both the 4.7M lane (final checkpoints) and the 37.9M lane (mid-training), close to
$1/\sqrt{16}$.
Because AdamH normalizes the step of each lane's matrices, the updates keep the same size.
The sharpest
direction of the loss moves all lanes together.
In the 16-lane model of the 37.9M lane in mid-training, cross-lane terms
make up 85\% of the curvature along the top Hessian eigenvector, the lanes' contributions to the input of the output
head change in nearly the same direction (mean pairwise cosine 0.99), and the curvature along the whole vector is 14
times the mean curvature along its single-lane parts.
These measurements describe how the optimization differs between
lane counts; they do not change the conclusion that the training horizon explains the fall of the best rate.

\section{Recipe robustness}
\label{app:robust}

Both models use one recipe, tuned for dense models.
Here we check whether the recipe favours the \model{}, which
would inflate the gaps of Section~\ref{sec:quality}.
Two recipe changes help both models, and they pull in opposite
directions: a higher learning rate for the plain-Adam group helps the \bt{16} more, whereas a longer learning-rate decay
helps the dense model more.

\paragraph{The plain-Adam group.}
The recipe trains the input embedding and the normalization gains with plain Adam.
Raising that group's peak learning
rate 3.5 times lowers the final loss of every model we tried.
It helps the 76M dense model of the ladder by
11.4~\mce{}, a \bt{16} of the 4.7M lane on the fixed-tokens-per-parameter ray by 20.6~\mce{}, and a \bt{1} of the
same lane by 25.6~\mce{}.
Doubling the rate gives about half of these gains.
The \bt{16} and the dense model here train
on different numbers of tokens (1.69B and 3.48B), so the 9.2~\mce{} difference in their gains is suggestive rather
than a matched comparison, but it points toward a wider lead under this change.

\paragraph{The mixer's learning rate.}
The mixing logits are trained in the plain-Adam group at its learning rate.
Scaling only the mixer's learning rate by
3.5 or 10 helps the \bt{16} of the 4.7M lane on the fixed-tokens-per-parameter ray by 3.9 and 3.7~\mce{}.
On an
earlier recipe at the 185M scale, scaling it by 1.41 or 0.635 changed the final loss by $-0.5$ and $-0.1$~\mce{}.
The
mixer is therefore slightly under-tuned at the smallest scale, which again works against the \model{}.

\paragraph{The decay length.}
The recipe decays the learning rate linearly to zero over the last 20\% of steps.
At the 76M scale we branched both
models from their own checkpoints into decays of 10\%, 40\%, 60\% and 80\% of training with the same total number of
steps (Table~\ref{tab:decay_length}).
Both models do best with a decay of about 40\%, which lowers the final loss by
14.4~\mce{} for the dense model and 12.7 for the \bt{16}; the dense model is equally good at 60\%.
The \bt{16}'s lead
shrinks as the decay lengthens, from 8.6~\mce{} with a 10\% decay to 3.8 with an 80\% decay, and at each model's best
decay length it is 5.9~\mce{}, against 7.6 with the recipe's 20\%.
Up to 40\% the shrinkage has a simple cause: at the
peak learning rate the dense model carries slightly more loss from the noise of its updates, and a longer decay removes
more of it (see the next paragraph).
Beyond 40\% the \bt{16} also loses more than the dense model as time at the peak
learning rate is cut.
At the 604M scale we tested one longer decay, branching both models at 61\% of training into a
linear decay to zero.
Against the recipe's decay run under the same conditions, it lowers the final loss by
20.6~\mce{} for the dense model and 19.5 for the \bt{16}, so the lead shrinks by $1.1 \pm 0.2$~\mce{}, to 2.5.
At the
2.7B scale, a 10\% decay increases final loss by about 28~\mce{} for both models and widens the lead from 3.1 to 4.1~\mce{}.
The leads of
Section~\ref{sec:quality}, measured with the recipe's 20\% decay, are therefore somewhat larger than with a decay that
suits both models.

\paragraph{Why the dense model gains more from the decay.}
At a constant learning rate, part of the loss comes from the noise of the updates, and the decay removes it.
To measure
this part at 76M, we branched each model at two-thirds of training into a 5,000-step decay to zero and compared it
with its constant-rate continuation at the end of the decay.
The decay lowers the loss by $170.8 \pm 0.7$~\mce{} for
the dense model and $167.2 \pm 0.6$ for the \bt{16}, so the dense model carries about 2\%, or 3.6~\mce{}, more loss from
learning-rate noise.
Exchanging groups of weights between the decayed and the constant-rate models shows that this
difference sits in the body of the network rather than in the embedding or the output head.
Compared with the dense
control that has the \bt{16}'s width and heads (Section~\ref{sec:model}), the \bt{16}'s attention holds 9\% to 11\% less of
this noise per parameter, and its FFN 1\% to 4\% less.
Two more 76M runs, each with one seed, identify the cause.
A
\bt{16} whose optimizer normalizes each layer's matrices across all lanes, as in the dense model, rather than each lane's
matrices separately, is at least as quiet as the standard \bt{16}, so the per-lane optimizer is not the cause.
A
\bt{16} whose mixers are replaced by a uniform average, so that all lanes share one residual stream
(Section~\ref{sec:model}), keeps only about 30\% of the \bt{16}'s reduction in noise relative to the dense control.
Its
final loss, 2.9540, is within $0.02 \pm 0.27$~\mce{} of the dense model's, so it also loses the whole 7.6~\mce{} lead.
The
lanes' separate residual streams are therefore most of what keeps them quieter at the peak learning rate, and at this
scale they account for all of the \bt{16}'s advantage over the dense model.

\begin{table}[h]
\centering
\small
\caption{Final loss of the 76M and 604M pairs for different lengths of the linear learning-rate decay, with the same
total number of steps (nats, all 2,048 validation sequences), and the \bt{16}'s lead (\mce{}).
The recipe uses 20\%.
At
604M the dense 20\% row reruns the recipe's schedule from the branch point under the same conditions as the 39\% branch;
it ends 0.1~\mce{} above the original dense model of Table~\ref{tab:ladder_compact}.}
\label{tab:decay_length}
\begin{tabular}{lrrrr}
\toprule
scale & decay & dense & \bt{16} & \bt{16} $-$ dense \\
\midrule
76M & 10\% & 2.9746 & 2.9660 & $-8.6$ \\
 & 20\% & 2.9539 & 2.9463 & $-7.6$ \\
 & 40\% & 2.9395 & 2.9336 & $-5.9$ \\
 & 60\% & 2.9395 & 2.9347 & $-4.8$ \\
 & 80\% & 2.9489 & 2.9450 & $-3.8$ \\
\midrule
604M & 20\% & 2.4752 & 2.4716 & $-3.6$ \\
 & 39\% & 2.4545 & 2.4520 & $-2.5$ \\
\bottomrule
\end{tabular}
\end{table}

\paragraph{The learning-rate rule.}
On the fixed-tokens-per-parameter grid the rule's learning rate is the best multiplier we measured for six of eight
bracketed runs, including both \bt{16} runs.
For the \bt{2} and \bt{4} of the 4.7M lane, 1.4 times the rule is better by 2.6
and 0.7~\mce{} (Table~\ref{tab:lr_transfer}).
The rule is therefore close to optimal at both ends of the lane axis.

\section{Lane-grid fits}
\label{app:gridfits}

This appendix gives the details behind the lane axis of Section~\ref{sec:axes}: the two-variable fits of the
fixed-tokens-per-parameter grid, the seed spread along the lane axis, and 8 against 16 lanes on the ladder.
Table~\ref{tab:lane_grid_fits} lists the fits.
In all of them $N$ is the non-embedding parameter count of one lane in
units of $10^{7}$ and $n$ is the lane count.

\paragraph{The fixed-tokens-per-parameter grid.}
This grid has 29 runs at 22.342 tokens per non-embedding parameter: the 4.7M, 11.6M, 37.9M and 88.2M lanes at $n = 1$,
2, 4, 8, 12 and 16, and the 171M lane at the same lane counts, held out (its 16-lane run is the 2.7B \bt{16} of the
ladder).
Because every run sits
on one ray of tokens per parameter, compute and data are functions of $N$ and $n$, and a law in $(N, n)$ is a law in
per-lane compute and lane count.
We fit the lane law only on this grid.
On the iso-token grid of the rehearsals
(Appendix~\ref{app:rehearsal}), every lane count of a lane trains on the tokens of its 16-lane model, so the one-lane model
sees 16 times as many tokens per parameter as the 16-lane model, and a law in $N$ and $n$ would mix the effect of lanes
with that of data per parameter.
We fitted two forms.
The effective-lane form treats $n$ lanes as a single model of
$n^{\gamma} N$ parameters,
\begin{equation*}
L = E + A\,(n^{\gamma} N)^{-\alpha},
\end{equation*}
and the additive form of Eq.~\ref{eq:f4} adds a lane-dependent term to a lane-size term.
Our pre-registered fits used all
24 runs of the four smaller lanes.
Both drift on the 171M lane as $n$ grows: the effective-lane form from $+17.2$~\mce{}
at one lane to $-15.3$ at 16, and the additive form from $0.0$ to $-16.2$.
Extrapolated to one 283M lane of the 4.5B
\bt{16} at 16 lanes, they miss its final loss by $-24.3$ and $-23.0$~\mce{}.

\paragraph{Without the one-lane models.}
A one-lane model is a dense transformer with no mixer, so it need not lie on the curve of the mixed models.
Fitted on the
20 runs with two or more lanes, the additive form misses the 171M lane by $+0.2$, $+1.2$, $+2.6$, $+2.1$ and $-0.1$~\mce{}
at 2 to 16 lanes (1.6~\mce{} RMS) and one lane of the 4.5B \bt{16} by $-1.9$~\mce{}; this is the fit of
Figure~\ref{fig:lane_grid_law} and Section~\ref{sec:axes}.
Its in-sample error is 3.6~\mce{} RMS.
Its leave-one-lane-out
error among the four fitted lanes, 14.5~\mce{} RMS, comes mostly from the smallest and the largest of them (22.4 and
14.2~\mce{} RMS), to which the other three must extrapolate.
The four runs with the fewest tokens, the one- and two-lane
models of the 4.7M and 11.6M lanes, train their vocabulary tables on fewer than two tokens per table parameter.
Leaving out
these four instead gives errors between $-9.2$ and $+1.8$~\mce{} on the 171M lane and $-0.6$~\mce{} on the 4.5B lane, and
leaving out both the one-lane models and the starved runs gives 2.1~\mce{} RMS and $+0.6$~\mce{}
(Table~\ref{tab:lane_grid_fits}).
Most of the drift of the pre-registered fits therefore comes from the one-lane models,
and the starved two-lane runs do little harm once those are gone.
The 4.5B model trains on 21.7 rather than 22.3 tokens per
non-embedding parameter.
We chose these fits, and scored the 4.5B lane, after the held-out lane and the 4.5B final were
known, so these errors are held out but not pre-registered.

\paragraph{Using every lane count in the slice rule.}
The slice rule of Eq.~\ref{eq:bt2_rule} uses one ratio, $\ln(L_{16}/L_2)$, per lane size.
Among the two-lane forms we
registered before scoring the held-out lane, those built on the shape of the whole lane-count curve, scaled by the step
from one to two lanes, had leave-one-width-out errors of 65 to 124~\mce{} RMS, against 9.5 for Eq.~\ref{eq:bt2_rule}.
A
more careful extension that also uses the lane counts in between models the loss at every lane count from the two-lane loss, $L_n = L_2 \exp\bigl[(a + b \ln N)\, h(n)\bigr]$ with
$h(n) = \bigl(1 - (n/2)^{-g}\bigr) / \bigl(1 - 8^{-g}\bigr)$, which rises from $h(2) = 0$ to $h(16) = 1$ and levels off, so
that at $n = 16$ it is Eq.~\ref{eq:bt2_rule}.
After the 4.5B final was known, we fitted $a$, $b$ and $g$ to the 16 ratios
$\ln(L_n/L_2)$ of the four calibration lanes at $n = 4$, 8, 12 and 16, which gives $a = -0.33182$, $b = 0.007267$ and
$g = 0.114$, close to the frozen $a = -0.32755$ and $b = 0.007002$.
The curve fits the held-out 171M lane within 2.6~\mce{}
at every lane count, but it improves the 16-lane forecast only modestly (Table~\ref{tab:slice_variants}).
The ratio
implied by the lane law, fitted on all 20 runs, does better on the calibration lanes and on the 171M lane but worse on the
4.5B lane, and two other forms do worse than the frozen rule.
Adding the 171M lane as a fifth calibration lane helps
about as much as the extra lane counts: with five lanes the leave-one-width-out error is 8.2~\mce{} RMS for the frozen form
and 7.1 for the saturating curve.
The main error of every variant is how the ratio changes with lane size, which only
more lane sizes can pin down.
The frozen rule and the two best variants forecast the 4.5B \bt{16} within 4~\mce{}, well
inside the frozen band, so this one target cannot tell them apart.

\begin{table}[h]
\centering
\small
\caption{Ways to forecast the 16-lane loss from the two-lane loss of the same lane, $L_{16} = L_2 \exp(\hat r)$, that differ
in how the ratio $\hat r$ is estimated from the calibration lanes (4.7M to 88.2M).
Errors are actual minus forecast in
\mce{}: the leave-one-width-out RMS over the calibration lanes, the held-out 171M lane, and one 283M lane of the 4.5B
\bt{16}.
Only the frozen rule was scored blind on the 4.5B lane; every other entry is post hoc.}
\label{tab:slice_variants}
\begin{tabular}{llrrr}
\toprule
ratio $\hat r$ & lane counts used & leave-one-out & 171M & 4.5B \\
\midrule
Eq.~\ref{eq:bt2_rule} as frozen, $a + b \ln N$ & 2 and 16 & 9.5 & $+3.1$ & $+1.3$ \\
saturating curve in $n$, at $n = 16$ & 2 to 16 & 8.7 & $+1.4$ & $-0.5$ \\
lane law, $\ln\bigl(L(N,16)/L(N,2)\bigr)$ & 2 to 16 & 6.7 & $-0.2$ & $-3.6$ \\
lane-law term on $L_2$, $L_2 - B N^{-\delta}(2^{-\beta} - n^{-\beta})$ & 2 to 16 & 10.3 & $-2.9$ & $-6.9$ \\
power law in $n$, $(a + b \ln N) \ln(n/2)$ & 2 to 16 & 12.3 & $+8.4$ & $+6.1$ \\
\bottomrule
\end{tabular}
\end{table}

\paragraph{Seed spread along the lane axis.}
To see whether more lanes make the final loss less sensitive to the random initialization, we trained the 4.7M and
11.6M lanes of the fixed-tokens-per-parameter grid at $n = 2$, 4, 8 and 16 with three more seeds each; for the 11.6M lane at 2 and 16 lanes, one
of them came from an earlier replicate.
A seed changes only the initialization; every run reads the same data in the
same order.
We registered the analysis before any of the new runs started: for each
lane and lane count, the standard deviation of the four final losses, and a fit of
$\ln \mathrm{SD} = a_{\text{lane}} - s \ln n$ with $s$ shared by the two lanes.
The spread falls with lane count
(Table~\ref{tab:seed_spread}): $s = 0.47 \pm 0.19$, with a 90\% interval of 0.16 to 0.77, close to the $s = 1/2$
expected if the lanes' contributions fluctuate independently and the loss averages them.
From 2 to 16 lanes the
standard deviation falls 2.3 times for the 4.7M lane and 3.0 times for the 11.6M lane, to 3.3 and 1.7~\mce{}.
Without
the two-lane runs, whose vocabulary tables see fewer than two tokens per parameter, the estimate is $0.35 \pm 0.29$ and
its interval includes zero, so the evidence rests partly on the step from two to four lanes.
The same seeds show how
much of the slice rule's calibration error is seed noise.
Applied to each seed's \bt{2} and \bt{16}, the rule fitted
without the lane in question misses the 16-lane loss by $+13.1$, $+15.1$, $+23.0$ and $+2.8$~\mce{} for the 4.7M lane
and by $-11.2$, $-9.3$, $-12.9$ and $-6.6$~\mce{} for the 11.6M lane.
At these widths the rule's error is therefore
mostly systematic.

\begin{table}[h]
\centering
\small
\caption{Seed spread of the final loss on the fixed-tokens-per-parameter grid: standard deviation and range (largest
minus smallest) of four seeds, in \mce{}.
The fit $\ln \mathrm{SD} = a_{\text{lane}} - s \ln n$ over all eight cells gives
$s = 0.47 \pm 0.19$.}
\label{tab:seed_spread}
\begin{tabular}{rrrrr}
\toprule
 & \multicolumn{2}{c}{4.7M lane} & \multicolumn{2}{c}{11.6M lane} \\
\cmidrule(lr){2-3}\cmidrule(lr){4-5}
lanes $n$ & SD & range & SD & range \\
\midrule
2 & 7.6 & 16.6 & 5.2 & 11.0 \\
4 & 5.9 & 12.3 & 2.6 & 6.1 \\
8 & 4.2 & 8.8 & 1.7 & 3.9 \\
16 & 3.3 & 6.9 & 1.7 & 3.7 \\
\bottomrule
\end{tabular}
\end{table}

\paragraph{Eight against sixteen lanes on the ladder.}
Table~\ref{tab:lane_count_k} compares 8- and 16-lane models with dense at FFN ratios $k = 4$ and $k = 8$ on the five
smaller scales.
At $k = 4$ the 16-lane model beats the 8-lane model at every scale; at $k = 8$ the lanes are narrower than
the dense model and both lane counts lose to dense at the smaller scales.

\begin{table*}[t]
\centering
\small
\caption{Final loss minus the dense model of the same size (mCE) for 8 and 16 lanes at FFN ratios k = 4 and 8, by non-embedding parameters; s1 marks a second seed.}
\label{tab:lane_count_k}
\setbox0\hbox{\begin{tabular}{lrrrrr}
\toprule
design & 76M & 185M & 604M & 1.4B & 2.7B \\
\midrule
16 lanes, k = 4 (BT-16) & $-$7.63 (s1 $-$9.46) & $-$5.77 & $-$3.47 & $-$4.38 (s1 $-$3.95) & $-$3.12 (s1 $-$3.12) \\
8 lanes, k = 4 & $-$1.64 & $-$4.46 & $-$1.63 & $-$3.16 (s1 $-$2.66) & $-$1.33 \\
16 lanes, k = 8 & +2.04 & +3.50 & $-$0.88 & +0.04 & $-$1.79 \\
8 lanes, k = 8 (BT-8) & +6.79 & +5.92 & +2.98 & $-$1.96 & $-$0.40 (s1 +0.44) \\
8 lanes, k = 8 (BT-8), repeat run & +7.29 & +6.08 & +3.03 & --- & --- \\
16 $-$ 8 lanes at k = 4 & $-$5.99 & $-$1.31 & $-$1.84 & $-$1.22 & $-$1.79 \\
16 $-$ 8 lanes at k = 8 & $-$4.75 & $-$2.41 & $-$3.86 & +2.00 & $-$1.39 \\
\bottomrule
\end{tabular}}%
\ifdim\wd0>\linewidth\resizebox{\linewidth}{!}{\box0}\else\hbox to\linewidth{\hss\box0\hss}\fi
\end{table*}

\begin{table*}[t]
\centering
\small
\caption{Two-variable scaling fits on the fixed-tokens-per-parameter lane grid (final loss on all 2,048 validation sequences; errors in mCE).
N is one lane's non-embedding parameter count in units of 10 million, and the forms are defined in the text.
The held-out RMS leaves one lane out at a time; the last two columns score the held-out 171M lane and one 283M lane of the 4.5B \bt{16} at 16 lanes.}
\label{tab:lane_grid_fits}
\setbox0\hbox{\begin{tabular}{p{2.6cm}p{1.5cm}p{3.6cm}rrp{3.2cm}r}
\toprule
data & form & fitted parameters & RMS & held-out RMS & 171M lane: actual $-$ predicted at n = 1, 2, 4, 8, 12, 16 & 4.5B lane \\
\midrule
fixed tokens per parameter, all 24 runs (pre-registered) & effective lanes & E 1.17, A 2.66, $\alpha$ 0.166, $\gamma$ 1.05 & 15.7 & 19.1 & +17.2, +3.7, $-$7.3, $-$11.7, $-$13.3, $-$15.3 & $-$24.3 \\
 & additive & E 1.14, A 0.762, $\alpha$ 0.177, B 1.94, $\delta$ 0.156, $\beta$ 0.266 & 10.2 & 26.4 & $-$0.0, +8.2, +4.9, $-$2.2, $-$9.1, $-$16.2 & $-$23.0 \\
\midrule
fixed tokens per parameter, 20 runs with $\geq$ 2 tokens per vocabulary parameter (after the fact) & effective lanes & E 0.615, A 3.16, $\alpha$ 0.124, $\gamma$ 1.03 & 8.8 & 13.2 & +15.0, +2.3, $-$2.7, +3.1, +9.1, +13.0 & +16.1 \\
 & additive & E 0.869, A 0.559, $\alpha$ 0.215, B 2.35, $\delta$ 0.117, $\beta$ 0.186 & 3.6 & 14.4 & $-$9.2, $-$7.5, $-$6.5, $-$1.6, +1.2, +1.8 & $-$0.6 \\
\midrule
fixed tokens per parameter, 20 runs with two or more lanes (the main-text fit; after the fact) & additive & E 0.923, A 0.735, $\alpha$ 0.171, B 2.16, $\delta$ 0.133, $\beta$ 0.219 & 3.6 & 14.5 & ($-$6.4), +0.2, +1.2, +2.6, +2.1, $-$0.1 & $-$1.9 \\
fixed tokens per parameter, 18 runs with two or more lanes and $\geq$ 2 tokens per vocabulary parameter (after the fact) & additive & E 0.866, A 0.533, $\alpha$ 0.201, B 2.38, $\delta$ 0.123, $\beta$ 0.183 & 2.7 & 11.1 & ($-$0.4), $-$1.7, $-$3.0, +0.1, +2.1, +2.3 & +0.6 \\
\bottomrule
\end{tabular}}%
\ifdim\wd0>\linewidth\resizebox{\linewidth}{!}{\box0}\else\hbox to\linewidth{\hss\box0\hss}\fi
\end{table*}

\FloatBarrier
\section{Slices as rehearsals}
\label{app:rehearsal}

The iso-token grid trains every lane count of a lane on the tokens, batch, schedule, seed and data order of the lane's
\bt{16}, for the five lanes of the ladder's \bt{16} models at $n = 1$, 2, 4, 8, 12 and 16.
Its one- and two-lane models are therefore rehearsals of the five smaller \bt{16}
runs: they see the same batches at the same steps with the same learning rate, at $1/16$ and $1/8$ of the lane
computation.
This appendix reports how faithfully they rehearse the full runs.

\paragraph{Protocol settings.}
For our \bt{16} targets, the forecasting slice is a \bt{2} at matched tokens per parameter and the rehearsal is a
\bt{1} on the full token sequence.
They use $1/64$ and $1/16$ of the target's lane computation, respectively
(Section~\ref{sec:slices}).
The rehearsal uses the target's lane shape, batch size, token order, learning rates, schedule, and seed.
An optional learning-rate sweep on the forecasting slice brackets its recipe rate at $0.7\times$, $1\times$, and
$1.4\times$, then transfers the selected multiplier as in Section~\ref{sec:lrmethod}.

\paragraph{Stability.}
The gate checks for finite values and exact replay after a resume.
After 20\% of training, it checks that at least
about 80\% of the target's loss spikes coincide with rehearsal spikes and that the target-to-rehearsal gradient
norm ratio is within the range measured on smaller models.
None of the 30 runs of the grid produced a non-finite value.
Loss spikes, steps whose training loss rises more than six
robust standard deviations above the running median, fall on the same steps: 90\% to 98\% of the spikes of every
multi-lane model lie within one step of a spike of its \bt{1}, against under 1\% for shifted spike trains
(Table~\ref{tab:rehearsal_stability}), so the spikes are driven by the data and a rehearsal predicts where they occur.
A \bt{2} rehearsal does slightly better than a \bt{1}: 92\% to 95\% of the \bt{16}'s spikes fall on its spike steps,
against 91\% to 94\% on the \bt{1}'s, at every lane size.
The \bt{16}'s median gradient norm is 0.44 to 0.58 times the
\bt{1}'s and 0.53 to 0.67 times the \bt{2}'s, declining overall with lane size in both cases and steady over training, which gives
the range for the gradient-norm check of the stability gate.
Resumed runs replay their logged steps to a median of
0.15~\mce{}.

\begin{table*}[t]
\centering
\small
\caption{Stability transfer to the BT-16 on the iso-token grid, where every lane count of a lane trains on the tokens, batch, schedule, seed and data order of its BT-16, from a one-lane or a two-lane rehearsal.
Loss spikes are steps more than 6 robust standard deviations above the running median; the shares count the BT-16's spikes within one step of a rehearsal spike, against the chance level from shifted spike trains.}
\label{tab:rehearsal_stability}
\setbox0\hbox{\begin{tabular}{llrrrrrrr}
\toprule
lane & BT-16 model & steps & BT-1 loss spikes & BT-16 spikes on BT-1 steps & on BT-2 steps & chance (max) & grad norm BT-16 / BT-1 & BT-16 / BT-2 \\
\midrule
4.7M & 76M & 53,105 & 127 & 94\% & 95\% & 0.7\% & 0.58 & 0.67 \\
11.6M & 185M & 64,272 & 174 & 91\% & 92\% & 0.8\% & 0.56 & 0.63 \\
37.9M & 604M & 122,229 & 304 & 94\% & 95\% & 0.7\% & 0.55 & 0.64 \\
88.2M & 1.4B & 127,568 & 287 & 92\% & 95\% & 0.6\% & 0.49 & 0.56 \\
171M & 2.7B & 155,376 & 331 & 91\% & 92\% & 0.7\% & 0.44 & 0.53 \\
\bottomrule
\end{tabular}}%
\ifdim\wd0>\linewidth\resizebox{\linewidth}{!}{\box0}\else\hbox to\linewidth{\hss\box0\hss}\fi
\end{table*}

\paragraph{Forecasting during the run.}
At training fraction $f \geq 0.5$, the in-flight forecast of Algorithm~\ref{alg:derisk} uses the target's current
loss $L_t(f)$, the rehearsal's loss curve $L_{\text{ref}}$, and a correction $c(f)$ calibrated on the smaller
target--rehearsal pairs:
\begin{equation}
\hat L_{\text{in-flight}}(f) = L_t(f)\,c(f)\,\frac{L_{\text{ref}}(1)}{L_{\text{ref}}(f)}.
\label{eq:rehearsal_forecast}
\end{equation}
With a \bt{1} rehearsal it forecasts the five \bt{16} finals with RMS errors of 3.4~\mce{} at half of training and 3.0~\mce{} at 90\%;
with a \bt{2} rehearsal, 6.0 and 2.2~\mce{} (Table~\ref{tab:rehearsal_inflight}).
Without a rehearsal, extrapolating each
\bt{16} curve with the other lanes' shapes alone errs by 22 and 18~\mce{}, because the improvement left in the
learning-rate decay depends on the run.
At 30\% of training the forecasts from a rehearsal are still poor (12 to 13~\mce{}), which is why the
protocol starts them at half of training.

\begin{table*}[t]
\centering
\small
\caption{In-flight forecasts of the final loss of the five iso-token BT-16 models from their value at a fraction of training, by the rehearsal used as reference (actual minus predicted, mCE; the correction is fitted on the other four lanes).
'None' extrapolates the BT-16 curve with the other lanes' shapes alone.}
\label{tab:rehearsal_inflight}
\setbox0\hbox{\begin{tabular}{lrrrrll}
\toprule
reference & RMS at 30\% & at 50\% & at 70\% & at 90\% & errors at 50\% (4.7M \ldots{} 171M lane) & errors at 90\% \\
\midrule
BT-1 & 13.3 & 3.4 & 2.2 & 3.0 & $-$4.5, $-$4.0, +3.4, +3.4, +0.3 & +4.4, +2.0, +0.9, $-$1.4, $-$4.3 \\
BT-2 & 12.4 & 6.0 & 1.7 & 2.2 & $-$7.4, $-$7.3, +7.0, +4.7, +0.6 & +4.4, +0.5, $-$1.1, $-$0.8, $-$1.9 \\
none & 7.2 & 22.2 & 26.6 & 18.4 & +37.4, +15.0, $-$2.7, $-$12.5, $-$26.0 & +29.5, +15.2, $-$1.8, $-$13.2, $-$20.3 \\
\bottomrule
\end{tabular}}%
\ifdim\wd0>\linewidth\resizebox{\linewidth}{!}{\box0}\else\hbox to\linewidth{\hss\box0\hss}\fi
\end{table*}

\paragraph{Stop rule.}
Let $h_{\text{in-flight}}$ and $h_{\text{slice}}$ be the half-widths of the 68\% uncertainty bands for the
in-flight and pre-run forecasts.
We investigate the run when
\begin{equation}
\bigl|\hat L_{\text{in-flight}}(f)-\hat L_{\text{slice}}\bigr|
> 2\sqrt{h_{\text{in-flight}}^2+h_{\text{slice}}^2}.
\label{eq:stop_rule}
\end{equation}
Section~\ref{sec:forecast} reports the validation of this threshold.

\paragraph{The 4.5B rehearsal.}
The \bt{1} rehearsal of the 4.5B \bt{16}, scored by the plan of Appendix~\ref{app:prereg}, rehearsed the run's stability as
well as the smaller lanes did: 93\% of the \bt{16}'s loss spikes fell within one step of a spike of the rehearsal, against
91\% to 94\% on the smaller lanes, and the median ratio of their gradient norms was 0.41, close to the 0.45 that the trend
over the smaller lanes predicts for a 283M lane (Table~\ref{tab:rehearsal_stability}).
As a forecaster it did worse than on
the smaller lanes late in training: its in-flight errors were $+6.1$, $-2.1$, $-8.1$ and $-8.4$~\mce{} at 30\%, 50\%, 70\%
and 90\% of training, against RMS errors of 13.3, 3.4, 2.2 and 3.0~\mce{} on the smaller lanes.
Because the run's current
loss and the rehearsal's remaining improvement are measured, the whole error comes from the correction $c(f)$, fitted on
lanes of at most 171M parameters: late in training the 4.5B \bt{16} improved about 0.4\% more, relative to its rehearsal,
than the smaller lanes had.
Whether $c(f)$ drifts with lane size needs more targets to tell.

\paragraph{One slice cannot do both jobs.}
A rehearsal shares the target's tokens, so a \bt{2} rehearsal trains on eight times as many tokens per parameter as its
\bt{16}, and a \bt{1} on sixteen times as many.
That breaks the slice rule: fitted the same way on the iso-token grid,
$\ln(L_{16}/L_{\text{ref}})$ linear in $\ln N$ forecasts the five \bt{16} finals with leave-one-lane-out RMS errors of 26.0,
15.3, 11.5 and 6.5~\mce{} for references with 1, 2, 4 and 8 lanes, against 9.5 for a \bt{2} at the target's tokens per
parameter.
It also breaks the learning-rate check: the \bt{2} at the target's tokens per parameter has an optimum within
about 10\% of the \bt{16}'s on the fixed-tokens-per-parameter grid, whereas a rehearsal trains at a longer horizon and
prefers a higher rate (Appendix~\ref{app:lrmech}).
The protocol therefore trains two slices, the forecasting \bt{2} and the
rehearsal; a \bt{2} rehearsal requires twice a \bt{1}'s lane computation for its somewhat better monitoring.

\paragraph{Optimization.}
We compared the optimization of the \bt{1} and the \bt{16} of the 4.7M and the 171M lane in detail, from their
checkpoints and from short resumed segments with per-tensor logging.
Each lane of the \bt{16} has the \bt{1}'s shape, so
the two can be compared lane by lane.
Much is the same.
AdamH takes steps of the same relative size in every matrix of
every lane (ratio 1.000 to 1.001), and the lanes' gradients are as coherent from step to step as the \bt{1}'s (0.22
against 0.21 on a measure whose white-noise value is 0.23).
The output head receives a gradient of about the same size
(0.84 to 1.22 times), and the input embedding, trained with plain Adam, grows by the same factor (35 against 33 times for
the 4.7M lane, 99 against 97 times for the 171M lane).
Several things differ.
Each lane's gradient is 8 to 9 times smaller
than the \bt{1}'s, about twice the $1/16$ that averaging the lanes would give, so the global gradient clipping shrinks the
\bt{16}'s gradients about half as much (multipliers of 0.58 against 0.26 for the 171M lane).
Late in training the lanes
rotate further from their initial weights than the \bt{1}
does, their normalization gains are flatter over depth, and the mixers move from $\alpha = 0.7$ to an effective 0.88 to
0.90.
Each lane's residual stream is about a third of the \bt{1}'s, which the normalization hides, and at the shared
learning rate the \bt{16} runs at 1.3 to 2.4 times the \bt{1}'s sharpness in units of its step.
A rehearsal is therefore a
guide to stability, step sizes, gradient coherence and the shared tables, but not to the lane gradient's scale, the late
rotation, the gains, the mixers or the best learning rate: the \bt{1} trains on many more tokens per parameter than the
target, and its best rate is 3.5 times the rule or more where the \bt{16}'s is about the rule
(Appendix~\ref{app:lrmech}).
The protocol therefore uses the rehearsal for monitoring and sets the learning rate with
Eq.~\ref{eq:lr_rule}.

\section{Downstream evaluations}
\label{app:downstream}

We evaluated every ladder model and the available second seeds on held-out corpora, six zero-shot tasks and MMLU, with
one evaluation pipeline on our own checkpoints and item-paired comparisons between the \bt{16} and the dense model of the
same scale.
The standard errors in Tables~\ref{tab:downstream_ppl}--\ref{tab:downstream_mmlu} cover evaluation noise only;
seed noise is larger for several measures, and we estimate it from the second seeds.

Our scorer reproduces the prompts, answer choices and metrics of the Language Model Evaluation Harness 0.4.9
\citep{biderman2024lessons}, loads our checkpoints directly and computes in bfloat16 with the vocabulary projection
and log-softmax in 32-bit floating point, as for the validation loss.
Inputs carry no beginning-of-sequence token,
which the models never saw in training.
The zero-shot tasks are HellaSwag \citep{zellers2019hellaswag} (10,042
validation items), ARC-Easy and ARC-Challenge \citep{clark2018think} (2,376 and 1,172 test items),
WinoGrande \citep{sakaguchi2020winogrande} (1,267 validation items),
BoolQ \citep{clark2019boolq} (3,270 validation items) and the OpenAI version of LAMBADA \citep{paperno2016lambada}
(5,153 passages).
MMLU \citep{hendrycks2021mmlu} (14,042 test questions) is scored as multiple choice with five
examples and as cloze with zero and five examples.
A multiple-choice item counts as correct when the gold answer has
the highest summed log-likelihood; the normalized accuracy first divides each answer's log-likelihood by its length in
characters.
A LAMBADA passage counts as correct when greedy decoding reproduces its last word.
For held-out loss we
use the 62 test articles of WikiText-2 \citep{merity2016pointer}, scored in consecutive windows of up to 4,096 tokens,
and 2,048 documents from the C4 validation split of Paloma \citep{magnusson2024paloma}, each truncated to one
4,096-token sequence; both start every document with the end-of-sequence token that separates training documents,
and we report nats per token.
As a check of the scorer, it also scores the first 128 sequences of our validation set.
Standard errors are computed over items, and a difference between two models is paired item by item.

\begin{table*}[t]
\centering
\small
\caption{Held-out perplexity, BT-16 minus dense (negative favours BT-16; item-paired standard errors).}
\label{tab:downstream_ppl}
\setbox0\hbox{\begin{tabular}{lrrrr}
\toprule
model & Paloma C4 (mCE) & WikiText-2 (mCE) & ClimbMix, 128 seq. (mCE) & LAMBADA NLL (mnats per example) \\
\midrule
76M & $-$7.06 $\pm$ 1.13 & $-$7.30 $\pm$ 2.00 & $-$9.06 $\pm$ 1.11 & +22.5 $\pm$ 19.4 \\
185M & $-$4.39 $\pm$ 0.90 & $-$8.52 $\pm$ 1.69 & $-$6.22 $\pm$ 1.00 & +55.5 $\pm$ 17.4 \\
604M & $-$3.23 $\pm$ 0.77 & $-$1.72 $\pm$ 1.45 & $-$2.19 $\pm$ 0.87 & $-$22.9 $\pm$ 15.0 \\
1.4B & $-$3.00 $\pm$ 0.74 & $-$5.70 $\pm$ 1.41 & $-$5.12 $\pm$ 0.94 & $-$4.6 $\pm$ 13.5 \\
2.7B & $-$3.39 $\pm$ 0.73 & $-$4.99 $\pm$ 1.18 & $-$2.88 $\pm$ 0.83 & +1.4 $\pm$ 12.4 \\
4.5B & $-$0.84 $\pm$ 0.67 & $-$3.40 $\pm$ 1.47 & $-$5.13 $\pm$ 1.06 & $-$3.8 $\pm$ 11.7 \\
\bottomrule
\end{tabular}}%
\ifdim\wd0>\linewidth\resizebox{\linewidth}{!}{\box0}\else\hbox to\linewidth{\hss\box0\hss}\fi
\end{table*}

\paragraph{Held-out perplexity.}
The \bt{16} has lower loss than the dense model on Paloma's C4 split and on WikiText-2 at every scale
(Table~\ref{tab:downstream_ppl}); at 4.5B the C4 gap is small ($-0.8 \pm 0.7$~\mce{}) and the WikiText-2 gap is
$-3.4 \pm 1.5$~\mce{}.
Two seeds of one model differ by up to 2.1~\mce{} on C4 and 4.1~\mce{} on WikiText-2, so we pool the
six scales with an error that includes seed noise (Table~\ref{tab:downstream_pooled}): $-3.7 \pm 0.7$~\mce{} on C4 and
$-5.3 \pm 1.3$~\mce{} on WikiText-2.
LAMBADA's last-word likelihood is much noisier: at the smallest scale two more runs of
the identical \bt{16} configuration, a rerun and a second seed, are 70 and 113 mnats per example better than the first run
and both better than the dense model, so we treat LAMBADA differences as seed noise.

\begin{table*}[t]
\centering
\small
\caption{Held-out perplexity of BT-16 minus dense pooled over all scales, with item-paired and seed-aware standard errors.}
\label{tab:downstream_pooled}
\setbox0\hbox{\begin{tabular}{lrrrrr}
\toprule
corpus & scales & pooled gap & item-paired SE & seed-aware SE & \(|z|\) (seed-aware) \\
\midrule
Paloma C4 & 6 & $-$3.65 & 0.34 & 0.69 & 5.3 \\
WikiText-2 & 6 & $-$5.27 & 0.63 & 1.30 & 4.0 \\
ClimbMix, 128 seq. & 6 & $-$5.10 & 0.40 & 0.60 & 8.5 \\
\bottomrule
\end{tabular}}%
\ifdim\wd0>\linewidth\resizebox{\linewidth}{!}{\box0}\else\hbox to\linewidth{\hss\box0\hss}\fi
\end{table*}

\begin{table*}[t]
\centering
\small
\caption{Zero-shot accuracy, BT-16 minus dense, in points (item-paired standard errors).}
\label{tab:downstream_acc}
\setbox0\hbox{\begin{tabular}{lrrrrrr}
\toprule
model & HellaSwag & ARC-Easy & LAMBADA & ARC-Challenge & WinoGrande & BoolQ \\
\midrule
76M & $-$0.13 $\pm$ 0.29 & +0.93 $\pm$ 0.82 & $-$0.35 $\pm$ 0.47 & $-$0.17 $\pm$ 1.03 & $-$2.29 $\pm$ 1.63 & +1.59 $\pm$ 0.98 \\
185M & $-$0.13 $\pm$ 0.28 & $-$1.18 $\pm$ 0.80 & $-$1.47 $\pm$ 0.53 & +1.19 $\pm$ 1.05 & +1.26 $\pm$ 1.55 & $-$0.21 $\pm$ 0.80 \\
604M & $-$0.14 $\pm$ 0.29 & +1.26 $\pm$ 0.74 & +0.35 $\pm$ 0.55 & +1.45 $\pm$ 1.06 & +0.24 $\pm$ 1.53 & $-$1.04 $\pm$ 0.86 \\
1.4B & +0.26 $\pm$ 0.28 & +0.17 $\pm$ 0.61 & $-$0.62 $\pm$ 0.55 & +0.09 $\pm$ 1.06 & $-$0.95 $\pm$ 1.39 & +0.12 $\pm$ 1.05 \\
2.7B & +0.10 $\pm$ 0.26 & +0.34 $\pm$ 0.60 & $-$0.45 $\pm$ 0.55 & $-$0.60 $\pm$ 1.00 & $-$0.24 $\pm$ 1.30 & +0.49 $\pm$ 0.81 \\
4.5B & $-$0.03 $\pm$ 0.26 & $-$0.25 $\pm$ 0.56 & +0.56 $\pm$ 0.53 & $-$0.85 $\pm$ 0.98 & +0.79 $\pm$ 1.28 & $-$0.46 $\pm$ 0.78 \\
pooled & $-$0.01 $\pm$ 0.11 & +0.21 $\pm$ 0.28 & $-$0.33 $\pm$ 0.22 & +0.18 $\pm$ 0.42 & $-$0.20 $\pm$ 0.61 & +0.08 $\pm$ 0.35 \\
\bottomrule
\end{tabular}}%
\ifdim\wd0>\linewidth\resizebox{\linewidth}{!}{\box0}\else\hbox to\linewidth{\hss\box0\hss}\fi
\end{table*}

\paragraph{Zero-shot accuracy.}
None of the six tasks shows a reliable accuracy difference (Table~\ref{tab:downstream_acc}).
Across the six scales,
the pooled differences for individual tasks range from $-0.33$ to $+0.21$ percentage points.
BoolQ accuracy varies by
4 to 5 points between seeds of the same model.

\begin{table*}[t]
\centering
\small
\caption{MMLU, BT-16 minus dense (item-paired standard errors).}
\label{tab:downstream_mmlu}
\setbox0\hbox{\begin{tabular}{lrrrrr}
\toprule
model
 & \DownstreamTableHeader{MC 5-shot acc}{(pts)}
 & \DownstreamTableHeader{cloze 0-shot acc}{(pts)}
 & \DownstreamTableHeader{cloze 0-shot acc\_norm}{(pts)}
 & \DownstreamTableHeader{cloze 0-shot}{bits per byte (mbit/B)}
 & \DownstreamTableHeader{5-shot correct-answer}{bits per byte (mbit/B)} \\
\midrule
76M & $-$1.09 $\pm$ 0.53 & $-$0.17 $\pm$ 0.25 & $-$0.08 $\pm$ 0.27 & $-$5.6 $\pm$ 1.7 & $-$10.3 $\pm$ 1.6 \\
185M & +0.26 $\pm$ 0.49 & $-$0.25 $\pm$ 0.25 & +0.46 $\pm$ 0.27 & $-$19.8 $\pm$ 1.6 & $-$3.3 $\pm$ 1.4 \\
604M & $-$1.40 $\pm$ 0.50 & $-$0.21 $\pm$ 0.25 & +0.11 $\pm$ 0.28 & +0.4 $\pm$ 1.5 & +8.5 $\pm$ 1.3 \\
1.4B & +1.19 $\pm$ 0.43 & +0.38 $\pm$ 0.25 & $-$0.08 $\pm$ 0.29 & $-$8.7 $\pm$ 1.5 & $-$12.4 $\pm$ 1.2 \\
2.7B & +0.04 $\pm$ 0.40 & +0.04 $\pm$ 0.25 & $-$0.11 $\pm$ 0.27 & $-$32.2 $\pm$ 1.5 & $-$1.1 $\pm$ 1.2 \\
4.5B & +0.93 $\pm$ 0.41 & $-$0.01 $\pm$ 0.26 & +0.34 $\pm$ 0.27 & $-$1.9 $\pm$ 1.3 & +9.4 $\pm$ 1.3 \\
\bottomrule
\end{tabular}}%
\ifdim\wd0>\linewidth\resizebox{\linewidth}{!}{\box0}\else\hbox to\linewidth{\hss\box0\hss}\fi
\end{table*}

\paragraph{MMLU.}
Multiple-choice accuracy with five examples rises clearly above chance only for the 2.7B and 4.5B models (38.6\% and
46.5\% for dense), while cloze accuracy is above chance at every scale.
Pooled over the six scales, the two models cannot
be told apart in either format ($-0.01 \pm 0.19$ points for multiple choice).
The bits per byte assigned to the correct
answer are mixed: at 4.5B the five-shot measure favours the dense model by $9.4 \pm 1.3$~mbit per byte while the \bt{16}'s
multiple-choice accuracy is $0.9 \pm 0.4$ points higher, and pooled over the six scales the five-shot measure leans towards
the \bt{16} by $1.5 \pm 0.6$~mbit per byte before seed noise, which for this measure is several mbit per byte between seeds
of one model.
We therefore read MMLU as showing no regression in either direction.

\section{Pre-registration of the 4.5B forecasts}
\label{app:prereg}

We froze the forecasts for the 4.5B models in a single file while the \bt{16} was a third of the way through training.
Neither final was known, and the \bt{2} slice had not finished.
The file states, for each forecast, its formula, its
inputs, its prediction and its 68\% and 95\% bands where the method provides them:
\begin{itemize}
\item[(a)] the dense law, a reduced Chinchilla fit $L = E + A\,(x/10^{20})^{-\alpha}$ on the five dense finals from 76M to
2.7B, with $x = 6ND$ on budget parameters, for the 4.5B dense model, plus a variant on non-embedding parameters;
\item[(b)] the \bt{16} prior, the dense law plus the ladder's \bt{16} bonus, extrapolated linearly in the logarithm of the
non-embedding parameter count;
\item[(c)] the in-flight method of Algorithm~\ref{alg:derisk}, step 5, with the 4.5B dense run standing in for the
rehearsal and the correction $c(f)$ averaged over the five ladder pairs at matched training fractions;
\item[(d)] the dense run's own final plus the frozen bonus, to be applied when the dense final arrived;
\item[(e)] the \bt{2} slice rule of Eq.~\ref{eq:bt2_rule}, frozen before the held-out 171M lane was scored, with a band
from its leave-one-width-out error (68\% half-width 10.7~\mce{});
\item[(f)] the stability gate of Algorithm~\ref{alg:derisk}, step 4, with references from the ladder pairs.
\end{itemize}
It also lists, as bounds without bands, three two-variable laws in per-lane training compute and lane count (F4z,
F4 and K1) fitted on the iso-token grid of the rehearsals (Appendix~\ref{app:rehearsal}), and two decision rules.
We
report those bounds in Table~\ref{tab:forecast_details} as frozen, but do not use that grid for scaling fits in this
paper: on it the number of tokens per parameter grows sixteenfold from 16 lanes to one, so a law in lane size and lane
count mixes the effect of lanes with that of data per parameter (Appendix~\ref{app:gridfits}).
Before the run,
investigate if the slice forecast and the prior disagree by more than 1.5 times the root sum of squares of their errors
(18.8~\mce{}); they disagreed by 15.7~\mce{}, so no investigation was triggered.
During the run, investigate after 50\% of
training if the in-flight forecast misses the prior by more than twice its band.

After a validation on the ladder showed that the in-flight rule as written false-alarms on most healthy runs, we froze an
addendum that adds the corrected rule of step 6 without changing the original (Section~\ref{sec:forecast}).
Both files
were written before the \bt{2}, dense or \bt{16} final existed.
After the \bt{16} finished, we scored every forecast once
against the three finals, without refitting any of them.
Table~\ref{tab:forecast_details} gives the full set of frozen
predictions and bands, and Table~\ref{tab:forecast_costs} records the runs and computation behind them.
Item (c) used the dense run
only because no rehearsal existed when we froze the file; a run of the target's size requires as much training computation as the target and is
not a reference in practice.
Its forecasts from the \bt{16}'s own curve were within 2.4~\mce{} of the final from 30\% of
training on, and the corrected stop rule, comparing them with the prior (b), fired once, at a single outlying evaluation
of the dense run.

\begin{table}[!htbp]
\centering
\small
\caption{Frozen forecasts and bounds for the 4.5B models.
Errors are observed loss minus forecast.
The 68\%
and 95\% columns give uncertainty half-widths in milli-nats where supplied by the method.}
\label{tab:forecast_details}
\begin{tabular*}{\linewidth}{@{\extracolsep{\fill}}llrrrr@{}}
\toprule
Method & Fit parameter count & Loss (nats) & 68\% & 95\% & Error (\mce{}) \\
\midrule
\multicolumn{6}{@{}l}{\textit{\bt{16} target}} \\
\bt{2} slice with ratio (e) & Non-embedding & 2.08853 & 10.7 & 26.2 & $+1.3$ \\
Dense law + bonus (b) & Budget & 2.10422 & 10.0 & 23.3 & $-14.4$ \\
Dense law + bonus (b$'$) & Non-embedding & 2.09702 & --- & --- & $-7.2$ \\
Full dense run + bonus (d) & Non-embedding & 2.09118 & 1.8 & 4.9 & $-1.4$ \\
F4z (bound) & Non-embedding & 2.07533 & --- & --- & $+14.5$ \\
F4 (bound) & Non-embedding & 2.08680 & --- & --- & $+3.0$ \\
K1 (bound) & Non-embedding & 2.09012 & --- & --- & $-0.3$ \\
\addlinespace
\multicolumn{6}{@{}l}{\textit{Dense target}} \\
Dense law (a) & Budget & 2.10656 & 10.5 & 24.4 & $-13.0$ \\
Dense law (a$'$) & Non-embedding & 2.09936 & 2.2 & 5.0 & $-5.8$ \\
\bottomrule
\end{tabular*}
\end{table}

\begin{table}[!htbp]
\centering
\small
\caption{Runs and computational cost for the frozen forecasts and bounds.
Ratios are multiples of the 4.5B
\bt{16} target's $6ND$ estimate.
Each pair gives budget-parameter and non-embedding-parameter accounting, respectively.}
\label{tab:forecast_costs}
\begin{tabular*}{\linewidth}{@{\extracolsep{\fill}}lp{0.23\linewidth}p{0.20\linewidth}rr@{}}
\toprule
Method & Calibration runs & New runs & Calibration cost & New-run cost \\
\midrule
(a), (a$'$) & Five dense ladder runs & None & 0.53 / 0.50 & --- \\
(b), (b$'$) & Five dense/\bt{16} ladder pairs & None & 1.06 / 1.01 & --- \\
F4z, F4, K1 & 30 lane-grid runs & None & 1.65 / 1.36 & --- \\
(e) & Eight lane-grid runs & \bt{2} at target width & 0.14 / 0.12 & 0.024 / 0.016 \\
(d) & Five dense/\bt{16} ladder pairs & 4.5B dense run & 1.06 / 1.01 & 1.00 / 1.00 \\
\bottomrule
\end{tabular*}
\end{table}

\paragraph{The rehearsal.} After the \bt{16} had finished, we trained its \bt{1} rehearsal on the same tokens, data
order, schedule, seed and learning rates.
Before the rehearsal produced any evaluation, we froze a second file that fixes
the in-flight forecast with the rehearsal as reference (the correction $c(f)$
and the 68\% and 95\% bands as tables from the five smaller lanes), the stop rule against the slice's forecast, and the
stability gate with its pass ranges, including the gradient-norm ratio predicted for the 283M lane (0.45, pass range 0.32
to 0.57).
Unlike the first file, it was written after the target's final was known, so these results are not blind.
We
scored the rehearsal once and report the results in Section~\ref{sec:forecast}.

\paragraph{Compute accounting.}
Under head-inclusive $6ND$ accounting relative to the 4.5B \bt{16}, the \bt{2} slice (final loss 2.5288) uses 2.4\%
of target compute, the eight runs calibrating its ratio use 13.9\% (reusable across targets), and the \bt{1} rehearsal
uses 13.7\% (6.2\% on non-embedding parameters alone).
Together, the slice, calibration and rehearsal total about 30\%
of one target run.

\section{Depth screens and matched-time comparison}
\label{app:depth_time}

This appendix reports two follow-up checks on the comparison with dense transformers in Section~\ref{sec:quality}:
varying depth at matched non-embedding parameters and tokens, and comparing dense and batched transformers at matched
accelerator time.
All final losses are pure next-token cross-entropy over all 2,048 validation sequences without z-loss.

\subsection{Depth at fixed parameter count}
At the 185M and 604M scales, we keep each rung's residual width (1,024 and 1,536) and token budget (6.32B and 16.02B
tokens), vary the number of layers across four depths, and adjust the attention head counts and FFN widths to match
non-embedding parameters across dense, \bt{4}, \bt{8} and \bt{16} (Table~\ref{tab:depth_grid_clean}).
All runs use seed
0 and the nominal recipe of Appendix~\ref{app:arch} with 20\% final decay.

At the baseline depths (11 and 16 layers), the runs reproduce Table~\ref{tab:ladder_compact} within 1.9~\mce{}.
Increasing depth improves every family up to the point where each lane reaches a single attention head.
Beyond that
floor, adding layers shrinks the per-lane FFN width: \bt{16} reaches an interior optimum at 19 layers (185M) and 28
layers (604M), after which narrowing its per-lane FFN (to 64 at 185M and 120 at 604M) raises loss by 11.9 and 1.9~\mce{}.
At the best screened depth for each family, \bt{16} trails dense by 4.5~\mce{} at 185M and 2.7~\mce{} at 604M, whereas
\bt{4} and \bt{8} stay ahead of or tied with dense.

\subsection{Matched accelerator time at 76M}
Because narrow lanes execute smaller matrix multiplications and additional per-sublayer mixing operations, batched
transformers take more accelerator time per update than a matched dense model in our current implementation.
To test
the effect on quality at fixed wall-clock budget, we compared eight shapes near 76M non-embedding parameters across ten
paired seeds on GB200s, setting each configuration's update count so that all runs consume the same steady GPU time
(within $-0.5\%$ to $+1.3\%$ of a 16-layer \bt{2} reference at 53,105 updates; Table~\ref{tab:matched_time_76m}).

\begin{table}[ht]
\centering
\small
\setlength{\tabcolsep}{4pt}
\caption{Matched-accelerator-time comparison at 76M non-embedding parameters (ten paired seeds per configuration, GB200).
Steady GPU-hours is updates times mean steady step time times GPU count.}
\label{tab:matched_time_76m}
\begin{tabular}{llrrrrr}
\toprule
Configuration & Width / heads / FFN & LR mult. & Updates & Mean CE & SD (\mce{}) & GPU-hours \\
\midrule
Dense, 16 layers & 768 / 6 / 1,536 & $1.0\times$ & 67,307 & \textbf{2.8953} & 1.6 & 14.72 \\
Dense, 16 layers & 768 / 6 / 1,536 & $1.2\times$ & 67,307 & 2.8967 & 1.2 & 14.77 \\
Dense, 32 layers & 768 / 3 / 768   & $1.2\times$ & 59,796 & 2.9040 & 2.5 & 14.83 \\
\midrule
\bt{2}, 16 layers & 768 / 3 / 768   & $1.0\times$ & 53,105 & 2.9280 & 1.5 & 14.80 \\
\bt{2}, 24 layers & 768 / 2 / 512   & $1.2\times$ & 46,411 & 2.9407 & 1.9 & 14.99 \\
\bt{2}, 8 layers  & 1,152 / 4 / 1,024 & $1.0\times$ & 54,372 & 2.9476 & 1.7 & 14.83 \\
\bt{4}, 6 layers  & 768 / 4 / 1,024 & $1.0\times$ & 61,864 & 2.9491 & 1.7 & 14.85 \\
\bt{4}, 24 layers & 768 / 1 / 256   & $1.2\times$ & 41,402 & 2.9549 & 1.1 & 14.81 \\
\bottomrule
\end{tabular}
\end{table}

At matched accelerator time, the 16-layer dense model completes 27\% more updates than the 16-layer \bt{2} reference and
beats the best batched transformer by 32.7~\mce{} (2.8953 against 2.9280; Bonferroni-corrected 95\% paired interval
29.3 to 36.0~\mce{}).
Every dense configuration leads every batched configuration by 24.1 to 59.5~\mce{}.
The quality
advantage of batched transformers in Section~\ref{sec:quality} is therefore a matched-token result; realizing it at
matched wall-clock time requires reducing the per-step overhead of narrow lanes.

\end{document}